%% file: main.tex
\documentclass{beingbeyond}
\usepackage[utf8]{inputenc}
\usepackage{capt-of}
\usepackage{tabularx}
\usepackage{algorithm}
\usepackage{algpseudocode}
\usepackage{needspace}
\usepackage{amsmath,amssymb}

\title{3D Manipulation Sketches\\
  Make Robot Data Generation Controllable}
\author[1,3,4,*]{Yangtao Chen}
\author[2,3,*]{Chuan Mao}
\author[3]{Zijun Pan}
\author[2,3]{Hongyu Duan}
\author[3,6]{Ziheng Xi}
\author[3]{Sipeng~Zheng}
\author[2,3]{Haiweng Xu}
\author[2,3]{Chaoyi Xu}
\author[1,4,\dagger]{Yanwei Fu}
\author[4,5,\dagger]{Yong-Lu Li}
\author[2,3,\dagger]{Zongqing Lu}
\renewcommand{\affiliation}[2][]{%
  \addtolist[#1]{#2}{\affiliationlist}{\affiliationformat}{\protect\quad\protect\linebreak[0]}%
}
\affiliation[1]{Fudan University}
\affiliation[2]{Peking University}
\affiliation[3]{BeingBeyond}
\affiliation[4]{Shanghai Innovation Institute}
\affiliation[5]{Shanghai~Jiao~Tong~University}
\affiliation[6]{Tsinghua University}
\contribution[*]{Equal contribution}
\contribution[\dagger]{Corresponding authors}
\checkdata[Date]{November 2026}

\input{sections/abstract}

\begin{document}
\begingroup
\patchcmd{\mymaketitle}{\vskip 6mm}{\vskip 3mm}{}%
  {\PackageError{sketch}{Could not set the title-to-author spacing}{}}
\patchcmd{\mymaketitle}{\affiliationlist\par \vskip 3mm}{\affiliationlist\par}{}%
  {\PackageError{sketch}{Could not set the affiliation-note spacing}{}}
\mymaketitle
\endgroup
\suppressfloats[t]

\begin{figure}[!t]
  \centering
  \includegraphics[width=\linewidth]{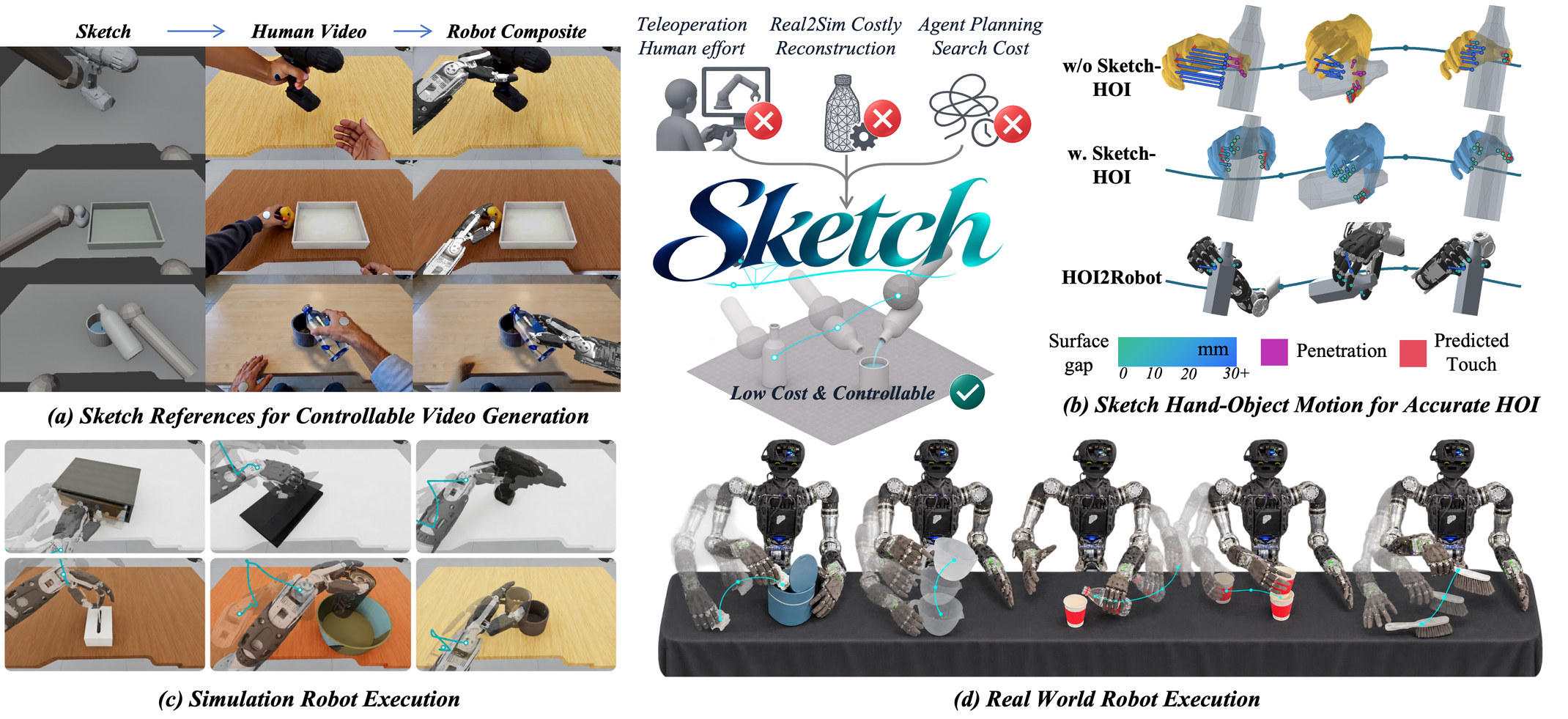}
  \caption{\textbf{\textit{Sketch} turns editable 3D interaction plans into robot demonstrations.} (a) Given a scene and a task, an editable sketch uses coarse object proxies and a moving hand proxy to specify the desired interaction and guide human video generation. (b) The same sketch supplies geometric and motion references for temporal alignment and hand-object interaction refinement, before the recovered motion is transferred to the robot. By sharing this lightweight representation across generation and motion recovery, Sketch links control over the intended interaction to robot data synthesis without detailed object reconstruction or articulated hand animation. (c--d) The resulting robot motions support execution in simulation and on a physical robot.}
  \label{fig:rolo-intro}
\end{figure}

\input{sections/introduction}
\input{sections/related_work}

\input{sections/method}

\input{sections/experiments}

\section{Conclusion and Limitations}
\input{sections/conclusion}
{
  \small
  \setlength{\bibsep}{2pt}
  \bibliographystyle{sections/ieeenat_fullname}
  \bibliography{refs}
}
\clearpage
\captionsetup{hypcap=false}

\appendix
\input{sections/appendix}

\end{document}

%% file: sections/abstract.tex
\abstract{
Robot learning relies on demonstrations that are costly to collect through teleoperation and difficult to synthesize for dexterous manipulation.
Generated human videos offer an alternative, but controlling interactions and recovering executable robot actions remain challenging.
We introduce \textbf{Sketch}, a robot demonstration synthesis framework built around lightweight, editable 3D manipulation sketches.
Each sketch combines coarse object proxies made of a few planar faces with a moving sphere representing intended hand motion.
Its rendering guides video generation, while the retained object geometry and trajectories provide metric references for action recovery.
Temporal alignment and contact refinement connect video-derived hand motion to these prescribed object trajectories and surfaces.
Robot grasp and motion synthesis, followed by compositing, produce synchronized visual observations, states, and action targets for policy learning.
Across 384 requests per method, Sketch achieves 70.31\% motion-control accuracy, compared with 9.11\% under text-only conditioning.
On a 72-case simulation benchmark, trajectory replay success reaches 40.3\%, compared with 18.1\% for the strongest evaluated baseline.
On five physical-robot tasks, expanding synthetic demonstrations from 216 to 648 with broader layout coverage raises $\pi_{0.5}$ policy success from 23\% to 41\% under the same training update budget.
See the project page at \url{https://research.beingbeyond.com/sketch}.
}

%% file: sections/introduction.tex
\section{Introduction}
\label{sec:introduction}


Generating robot demonstrations from scene observations and task descriptions requires both visual observations of the interaction and corresponding robot actions. Scene-based methods such as IGen~\cite{igen} and PRISM~\cite{prism} synthesize demonstrations through scene construction and motion planning, while video-based approaches recover motion from human interactions and generate robot data through retargeting and visual editing~\cite{phantom,deximit}. Video generation models further expand this route by synthesizing human interactions from task descriptions~\cite{gen2act,rigvid}. However, generating a video that follows the intended task does not ensure that accurate, executable robot actions can be recovered from it. Connecting interaction generation with action recovery remains a key challenge.

The first challenge is \emph{spatial control}. Task instructions often specify the goal
while leaving the contact region, approach direction, and object trajectory open.
For example, a video can show a cup being lifted even when the hand grips the rim
instead of the intended handle.
The second challenge is \emph{action recovery}. Monocular video leaves hand-object
geometry and contact ambiguous, and the recovered motion must fit the robot's
geometry and kinematics~\cite{hawor,fan2024hold}.

Our key idea is to \emph{use a single 3D interaction plan as a shared spatial reference for both video generation and action recovery}.
The plan specifies coarse object geometry, metric scale, contact regions, and motion trajectories. 
Its rendering guides the video model to synthesize realistic appearance and finger articulation, while the underlying geometric references are retained for downstream recovery. 
After generation, we temporally align the video with the plan and refine reconstructed hand motion against its prescribed object surfaces, enabling robot motion synthesis to reuse the intended spatial structure rather than infer it solely from generated pixels.


We implement this idea in \textbf{Sketch} (Fig.~\ref{fig:rolo-intro}).
From a calibrated RGB-D observation and a task specification, a vision-language
agent builds coarse object proxies, marks functional contact regions, and uses
a moving sphere to specify the intended hand path.
The rendered sketch and initial scene guide video generation without requiring
articulated hand animation or photorealistic scene reconstruction.
After hand-object refinement, we optimize the grasp and trajectory for the
target robot. Depth-aware compositing pairs the resulting robot motion with
synchronized RGB observations, states, and action targets for policy learning.
Edits to object placement, contact regions, or proxy trajectories carry through
to both video generation and action recovery.


We evaluate Sketch across three stages: generation controllability, executable motion recovery, and downstream policy learning. Across 384 paired generation requests, sketch guidance improves layout accuracy from 11.46\% to 73.18\% and motion accuracy from 9.11\% to 70.31\% compared with text-only conditioning. On a 72-case simulation benchmark, recovered robot trajectories achieve 40.3\% replay success, compared with 18.1\% for the strongest baseline. Policies trained on Sketch demonstrations also achieve higher overall success in simulation (22.04\% vs. 13.82\% for the strongest baseline). On five real-robot tasks, expanding synthetic demonstrations from 216 to 648 with broader layout coverage improves policy success from 23\% to 41\%, surpassing the 37\% achieved with 216 teleoperated demonstrations.


We make three contributions.
\begin{itemize}
    \item We introduce a lightweight, editable \emph{3D manipulation sketch} that serves as a shared spatial reference for video generation and robot action recovery. By specifying coarse object geometry, functional contact regions, and motion trajectories, the sketch enables controllable interaction generation while retaining metric references for downstream recovery.
    \item We develop a \emph{sketch-grounded demonstration synthesis pipeline} that temporally aligns generated videos with prescribed object motion, refines reconstructed hand-object interactions against the retained geometry, and adapts the recovered motion to robot-specific kinematic and contact constraints.
    \item We demonstrate the effectiveness of Sketch across \emph{generation controllability, robot trajectory execution, and downstream policy learning}. Experiments in simulation and on physical robots show improved spatial control, higher trajectory replay success, and the utility of synthesized demonstrations for training robot policies.
\end{itemize}




%% file: sections/related_work.tex
\section{Related Work}
\label{sec:related-work}

\noindent \textbf{Synthetic Demonstrations for Robot Learning.}
Robot training data can be synthesized by adapting existing
robot demonstrations~\cite{mimicgen,demogen,dexmimicgen,yuan2025demograsp},
planning in procedurally generated or scene-conditioned
simulations~\cite{robogen,igen,prism}, or recovering actions from
human interactions~\cite{phantom,real2render2real,deximit,doasido}.
Training observations are synthesized through simulation rendering,
point-cloud editing, or video
compositing~\cite{mimicgen,demogen,phantom,real2render2real,deximit}.
Generated videos further provide behavioral references from task
instructions and initial scenes, supporting video-conditioned
policies~\cite{gen2act}, motion recovery and
execution~\cite{rigvid,gen2real}, and demonstration synthesis~\cite{gen2dex}.
Hand reconstruction and visual editing also turn generated interactions
into supervision for adapting pretrained dexterous policies~\cite{wh0}.
Table~\ref{tab:related-work} summarizes representative approaches.
Sketch uses an editable 3D plan to specify motion
before video generation, then combines the generated appearance with
robot renderings to produce observation-action pairs without dynamics
rollouts during data synthesis.

\begin{table}[!htbp]
\centering
\caption{Comparison of robot demonstration generation methods, grouped by behavior source. \emph{Physics-free} indicates no dynamics simulation during data generation or grasp validation. RIGVid directly executes recovered motion without synthesizing training observations.}
\label{tab:related-work}
\begingroup
\setlength{\tabcolsep}{3pt}
\renewcommand{\arraystretch}{1.15}
\footnotesize
\begin{tabularx}{\columnwidth}{@{}l>{\raggedright\arraybackslash}X>{\raggedright\arraybackslash}Xc@{}}
\toprule
Method & Motion guidance & Training observations & \shortstack{Physics-\\free} \\
\midrule
\multicolumn{4}{@{}l}{\textit{Robot demonstrations}} \\
MimicGen~\cite{mimicgen} & Demo adaptation & Simulated images & No \\
DemoGen~\cite{demogen} & Demo adaptation & Edited point clouds & Yes \\
\addlinespace[3pt]
\midrule
\multicolumn{4}{@{}l}{\textit{Human videos}} \\
Phantom~\cite{phantom} & Recovered hand motion & Video compositing & Yes \\
R2R2R~\cite{real2render2real} & Tracked object motion & Scanned-scene renders & Yes \\
DexImit~\cite{deximit} & Recovered interaction & Synthetic point clouds & No \\
\addlinespace[3pt]
\midrule
\multicolumn{4}{@{}l}{\textit{Task and scene specifications}} \\
PRISM~\cite{prism} & Task/motion planning & Simulated images & No \\
RIGVid~\cite{rigvid} & Generated video & N/A & Yes \\
\addlinespace[2pt]
\textbf{Sketch (ours)} & \textbf{Editable 3D sketch} & Video compositing & \textbf{Yes} \\
\bottomrule
\end{tabularx}
\endgroup
\end{table}

\Needspace{3\baselineskip}
\noindent \textbf{Spatial and Motion Control in Video Generation.}
Trajectory- and entity-based conditioning provides explicit control
over object or camera motion beyond text
prompts~\cite{dragnuwa,motionctrl,draganything}.
3D previsualization uses rendered scene geometry and authored or
simulated motion to guide video synthesis from coarse
inputs~\cite{gpt4motion,i2v3d,previzwhiz}.
Physics-guided generation combines simulated dynamics with generative
refinement to connect visual motion to physical scene
structure~\cite{physgen}.
Scene- and hand-conditioned world models use static 3D scene renderings
and articulated hand-mesh sequences to generate interaction dynamics
while preserving scene and camera consistency~\cite{dexterousworldmodels}.
Sketch uses a sphere to specify the hand path and retains the same metric
scene for action recovery. This allows the pose estimates from video to be
aligned with the authored object trajectories and surfaces.

\noindent \textbf{Recovering Robot Demonstrations from Human Videos.}
Hand-motion and joint hand-object reconstruction estimate articulated
motion and interaction geometry from image
sequences~\cite{hawor,fan2024hold}.
Transferring these estimates to robots requires accounting for differences
in kinematics and contact geometry through retargeting, grasp synthesis,
and trajectory refinement~\cite{dexmv,deximit,doasido}.
Observation editing additionally addresses the visual embodiment
gap~\cite{phantom}, while scene-grounded reconstruction and physical
refinement support recovery from generated
videos~\cite{gen2dex,gen2real}.
VLM-grounded constraints further connect generated behavior to execution:
compositional constraints guide rollout selection and trajectory
optimization~\cite{zhang2026emboalignaligningvideogeneration}, while
structured motion phases, geometric targets, and orientation constraints
support skill transfer across scenes~\cite{v2strep}.
Sketch supplies object scale, contact regions, and coarse motion before
video generation. Reconstruction can therefore use the prescribed object
surfaces and trajectories directly.

%% file: sections/method.tex
\section{Method}
\label{sec:method}

\subsection{Pipeline Overview}
\label{sec:method-formulation}

\begin{figure}[!htb]
\centering
\includegraphics[width=\textwidth]{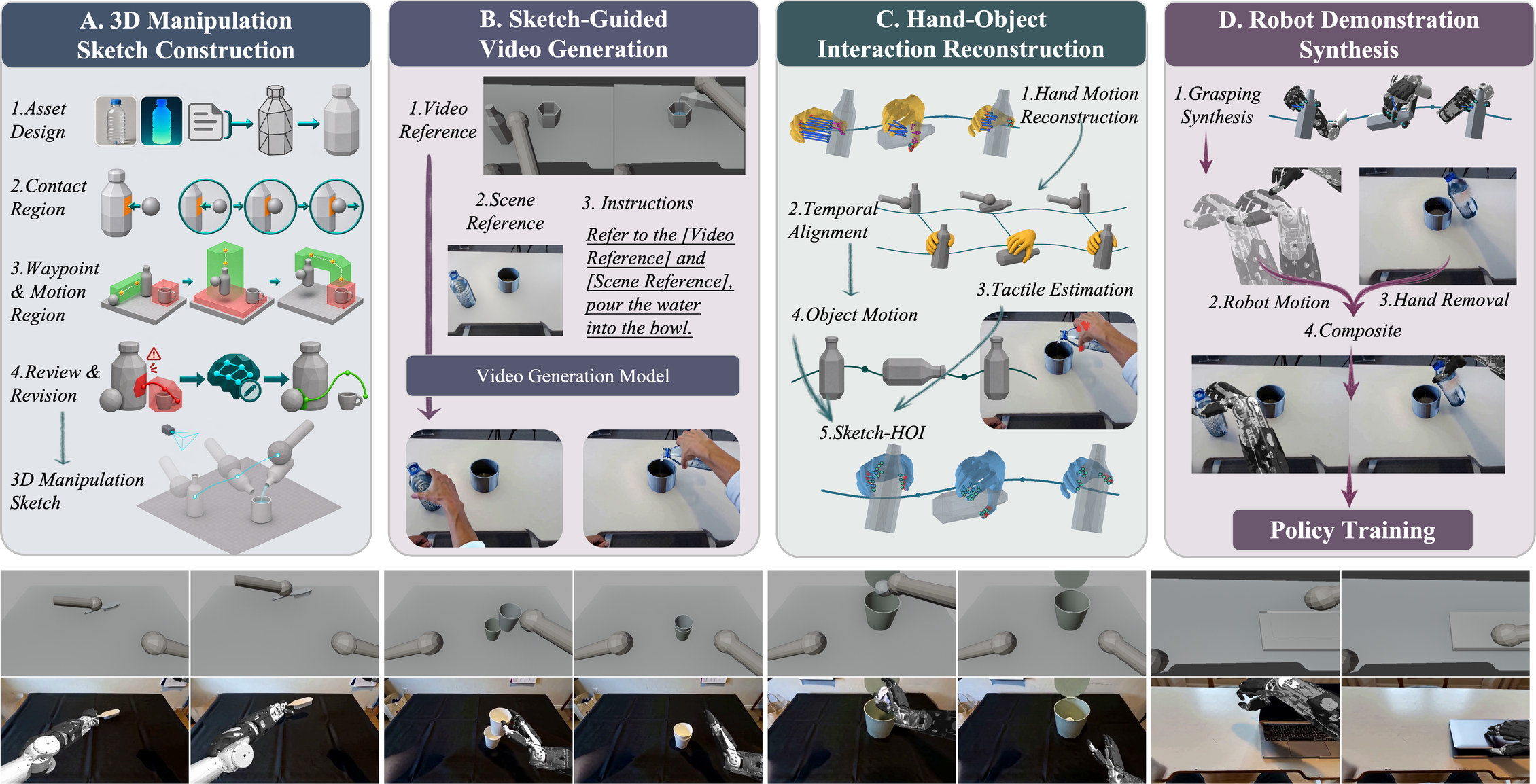}
\caption{
\textbf{Sketch generates robot demonstrations from editable 3D interaction plans.}
\textbf{(A)} An agent constructs and reviews a sketch comprising coarse object assets, contact regions, waypoints, and motion regions.
\textbf{(B)} The rendered sketch, scene reference, and task instruction guide human video generation.
\textbf{(C)} Reconstructed hand motion aligns the sketch to the video timeline; aligned object geometry and video-derived contact estimates guide hand-object refinement.
\textbf{(D)} The recovered interaction guides robot grasp and motion synthesis. Robot renderings are composited into the video after human-hand removal, producing observations paired with robot actions for policy training.
\textbf{Bottom:} Example sketch references (top row) and corresponding synthesized robot observations (bottom row) across tasks.
}
\label{fig:method-overview}
\end{figure}

Given a calibrated RGB-D observation and a task instruction, Sketch
synthesizes robot demonstrations through three steps
(Fig.~\ref{fig:method-overview}). First, an agent constructs a lightweight
3D sketch whose rendering guides human-video generation. The sketch
retains object geometry, functional contact regions, and motion paths.
Second, temporal alignment connects video-derived hand motion to the
sketch's object trajectories, and contact refinement recovers the
hand-object interaction. Third, the recovered interaction guides robot
grasp and motion synthesis. Robot renderings are composited into the
inpainted video and paired with synchronized robot states, action
targets, and the task instruction for policy learning.

\subsection{Sketch-Guided Video Generation}
\label{sec:method-sketch}

\noindent\textbf{Sketch Construction.}
Each sketch is an editable Blender scene with object proxies built from
a few planar faces and a moving hand-proxy sphere. Following 3D
previsualization~\cite{gpt4motion,i2v3d,previzwhiz}, we render coarse
motion while retaining the scene for interaction recovery. Calibrated
RGB-D observations supply placement, dimensions, and support geometry
without a pre-scanned asset library. The proxies retain task-relevant parts
and are labeled as manipulated objects, supports, or obstacles. Functional
contact regions are marked on their faces. A vision-language agent specifies
the operating hand, target part, event order, waypoints, and permitted motion
regions. A geometric planner computes the object and sphere trajectories
and checks support and obstacle clearance. If a check fails, the agent
revises the contact or path. A review of the rendering checks visibility
and whether the motion depicts the intended interaction.
For authored frame $j$, let $\mathbf b_j\in\mathbb R^3$ be the sphere
center, $T^o_j\in\mathrm{SE}(3)$ the pose of object $o$, and
$\mathcal M^o_j$ its local mesh. Sphere centers and object poses are
expressed in the sketch world frame. The retained sequences are
$\tau_{\mathrm{sph}}=(\mathbf b_j)_{j=1}^{M}$ and
$\tau_{\mathrm{obj}}^o=(T^o_j,\mathcal M^o_j)_{j=1}^{M}$.
Rigid objects retain a fixed local mesh; deforming objects may have
time-varying vertices. Construction and prompt details are provided in
Appendix~\ref{app:sketch-construction}.

\noindent\textbf{Sketch-conditioned Video Generation.}
\label{sec:method-video-generation}
We condition the frozen pretrained MiniMax H3 model~\cite{minimaxh3}
on the rendered sketch, initial scene, task instruction, and optional
object appearance references. The prompt associates proxies with these
references and requests a human hand following the sphere's path
with a fixed viewpoint. Reconstruction uses the sketch camera
calibration. The model supplies appearance and finger articulation.
The next stage aligns the timing of the generated motion with the sketch. Prompt details
are provided in Appendix~\ref{app:prompt-video}.

\subsection{Hand-object Interaction Reconstruction}
\label{sec:video_to_robot}

The sketch supplies metric object geometry, motion, and contact regions.
From the video, we estimate articulated hand motion and contact. We
align these sources in time, then refine the hand against the specified
object surfaces while preserving image agreement.

\noindent\textbf{Temporal Alignment.}
The generated video may depict the intended interaction at a different,
nonuniform pace from the sketch. We extract the image-plane palm
trajectory $\tau_{\mathrm{mano}}=(\mathbf p_i^{\mathrm{mano}})_{i=1}^{N}$
from raw HaWoR hand estimates~\cite{hawor} and project the sketch's
hand-proxy sphere trajectory $\tau_{\mathrm{sph}}$ into the same image
plane. Robustly normalized positions and motion directions define a
matching cost. Constrained dynamic time warping (DTW) produces a monotone
correspondence $\phi(i)$ from video frame $i$ to an original sketch frame,
giving the aligned object sequence
\begin{equation}
 \widetilde{X}^{o}_i
 =\bigl(T^o_{\phi(i)},\mathcal M^o_{\phi(i)}\bigr),
 \qquad \phi(i+1)\geq\phi(i).
 \label{eq:method-temporal-alignment}
\end{equation}
We select original sketch poses and meshes at $\phi(i)$, mapping the
interaction intervals onto the video timeline without altering the
authored trajectories or video timestamps. Matching details are provided in
Appendix~\ref{app:pipeline_dtw}.

\noindent\textbf{Dense Contact Estimation.}
We use a pretrained video-based contact predictor~\cite{tactohand} to
estimate dense contact probabilities over the MANO~\cite{mano} hand surface.
For hand $h$, $\pi_{i,v}^{h}\in[0,1]$ denotes the predicted contact
probability at vertex $v$ in video frame $i$. The dense probabilities guide HOI refinement, while thresholding them
produces binary contact states used to determine grasp acquisition and
release frames. Within each authored interval, persistent probabilities
and MANO mesh connectivity identify contacting hand-surface regions.
The interval's declared object and functional region determine their
binding targets: video evidence identifies contacting skin, while the
sketch specifies its target object region. Binding details are provided in
Appendix~\ref{app:contact-prediction}.

\noindent\textbf{Hand-object Refinement.}
The reconstructed hand may remain displaced from the aligned object
surfaces. We transform sketch geometry into the source camera frame
using known extrinsics and refine hand parameters $\Theta$: wrist poses,
finger articulation, and a clip-level scale. Object poses, meshes,
camera calibration, and frame times remain fixed. We group the objective as
\begin{equation}
 \min_{\Theta}\quad
 L_{\mathrm{image}}(\Theta)+L_{\mathrm{contact}}(\Theta)
 +L_{\mathrm{reg}}(\Theta).
 \label{eq:method-hoi-objective}
\end{equation}
$L_{\mathrm{image}}$ penalizes deviations from source HaWoR joint
projections. $L_{\mathrm{contact}}$ fits bound hand regions to designated
object surfaces with opposing normals and limits object-local drift
during sustained grasping. $L_{\mathrm{reg}}$ penalizes penetration and regularizes finger anatomy,
motion over time, and hand scale. Updates preserve attained
image alignment and acquired contacts. The refined hand and aligned
object motion guide robot synthesis. Full weighted terms and solver
details are provided in Appendix~\ref{app:pipeline_hoi}.

\Needspace{5\baselineskip}
\subsection{Robot Demonstration Synthesis}
\label{sec:method-export}

We use the refined human hand motion and the sketch geometry to generate
robot motion. We then composite the robot into the video and pair the rendered
observations with robot states and action targets.

\noindent\textbf{Contact-guided Motion Transfer.}
Differences in hand geometry mean that matching human joint motion alone
may not preserve contact. We initialize robot motion from the refined
human hand, then optimize the grasp against the sketch object geometry
using the robot's native finger surfaces. Video-derived contact evidence
identifies participating fingers, while the designated object regions
guide their placement. Contact, normal alignment, human-motion agreement,
and geometric clearance are weighted soft objectives; joint bounds and
mimic couplings are enforced. This permits changes to the human-derived
grasp to improve contact under the robot's geometry. The full objective is provided in
Appendix~\ref{app:robot-grasp}.

We connect the initial robot configuration to the optimized grasp through
a collision-aware approach. Subsequent motion follows human wrist
displacements relative to acquisition, anchored at the robot grasp pose.
Let $H_i$ be the smoothed human wrist pose and $F(\mathbf q_g)$ the
robot palm pose at acquisition frame $g$, both expressed in the source
camera frame. Robot poses use calibrated forward kinematics. The motion reference is
\begin{equation}
 F_i^{\mathrm{ref}}=
 H_iH_g^{-1}F(\mathbf q_g).
 \label{eq:method-motion-transfer}
\end{equation}
Inverse kinematics and velocity-constrained retiming convert the motion
reference into robot commands. Contact events determine grasp
acquisition, contact maintenance, and release. Planning details are
provided in Appendix~\ref{app:robot-planning}.

\noindent\textbf{Depth-aware Compositing.}
We remove the human using SAM3~\cite{sam3} segmentation and
ProPainter~\cite{propainter} inpainting, then composite robot renderings
into the resulting scene. Using the shared camera and aligned sketch
geometry, depth comparisons determine visibility between the robot,
moving objects, and static scene before blending.

\noindent\textbf{Synchronized Episode Export.}
Robot execution may introduce approach motions, holds, and timing changes
absent from the human video. A monotone mapping $\rho(t)$ associates each
robot timestep with a source-video frame. The same mapping selects the
inpainted background, aligned object state $\widetilde X^o_{\rho(t)}$,
and source contact events. Repeated source times hold the background
and object state while robot configurations can continue to change.
We render $\mathbf q_t$ against this scene, pair it with the same joint
state, and use $\mathbf q_{t+1}$ as the action target.
Each exported episode contains these observations, states, and action
targets together with the task instruction~\cite{lerobot}.
Synchronization details are provided in
Appendix~\ref{app:execution-synchronization}.

%% file: sections/experiments.tex
\section{Experiments}
\label{sec:experiments}

We evaluate how closely generated videos follow the sketch, whether the
recovered trajectories execute successfully in simulation, and how well
policies trained on the demonstrations perform in simulation and on a
physical robot. We also ablate temporal alignment and refinement and compare
the token cost of sketch construction with Real2Sim followed by motion planning.

\subsection{Experimental Setup}
\label{sec:experiment-setup}

\paragraph{Generation Protocol.}
We apply rule-based checks during sketch construction
(Section~\ref{sec:method-sketch}) and retain the generated videos and
demonstrations without further filtering or manual selection. We score
the original videos for controllability and include all 72 designated
replay cases in the success rate.

\paragraph{Simulation Benchmarks.}
We evaluate in Isaac Sim~\cite{isaacsim} with PhysX~\cite{physx}, using
the Adam-U robot on pick-and-place, functional grasping, and manipulation tasks.
The benchmark contains 24 task variants involving seen objects,
each defined by a manipulation goal and its associated object or object pair.
Each variant has 16 seen and four held-out layouts.
Trajectory replay directly executes generated robot actions on three
designated seen layouts for each of these 24 variants, yielding
72 evaluation cases.
Closed-loop policies are tested on seen objects with seen layouts, seen
objects with held-out layouts, and unseen objects. We evaluate 96, 96,
and 112 cases, respectively, for 304 rollouts per method. The first two
splits use four randomly selected seen layouts and all four held-out
layouts for each of the 24 seen-object variants. The unseen-object split
uses eight layouts for each of 14 variants. Each case receives one
rollout. Object splits are detailed in Appendix~\ref{app:benchmark-assets}.
Sketch uses $\pi_{0.5}$~\cite{pi05} for simulation policy learning.
Phantom uses an RGB Diffusion Policy~\cite{diffusionpolicy}, and DexImit uses DP3~\cite{dp3}.
Implementation details are provided in Appendix~\ref{app:baseline-reproduction}.
Success is determined from the simulated task state, including object
placement, grasping a designated functional region, or completion of
the manipulation goal. Appendix~\ref{app:simulation-benchmark} provides
the assets, task definitions, and layout details.

\paragraph{Real-robot Evaluation.}
We evaluate on five tasks with the Adam-U robot: brush pickup,
measuring-cup pickup, cup stacking, water pouring, and trash disposal.
The three training conditions use 216 teleoperated demonstrations,
216 Sketch demonstrations, and 648 Sketch demonstrations, respectively.
The two 216-demonstration datasets match in task and layout coverage.
The 648-demonstration dataset covers more layouts. All conditions use
$\pi_{0.5}$~\cite{pi05} with the same training update budget and evaluation cases.
Each task is evaluated over 20 trials. The robot and task objects are illustrated in Appendix~\ref{app:real-robot-setup}.

\begingroup
\setlength{\intextsep}{5pt plus 1pt minus 1pt}
\subsection{Main Results}
\label{sec:experiment-main-results}

\noindent\textbf{Controllability.}
\label{sec:experiment-extensions}
We compare Sketch with text-based conditioning (Text), which expresses
the same spatial and motion targets through instructions. Paired
generations share requests, random seeds, and appearance references.
Layout checks the object's initial image position and projected orientation.
Interaction checks the operating hand, contact region, and interaction mode,
while Motion compares relative trajectories in the image plane. Qwen3-VL~\cite{qwen3vl} provides
interaction observations for scoring.
Across 384 requests per method, Sketch achieves an average accuracy of
74.65\%, compared with 32.29\% for Text, equally weighting layout,
interaction, and motion (Table~\ref{tab:controllability-ablation}).
The largest gains are in layout and motion, the two aspects the rendered
sketch specifies directly through object placements and motion paths.
Figure~\ref{fig:control-comparison} shows a paired example. Metric and scoring details are in Appendix~\ref{app:diversity-protocol}.

\begin{table}[H]
\centering
\caption{Controllability accuracy (\%). $\Delta$ is the gain over text conditioning in percentage points.}
\label{tab:controllability-ablation}
\small
\setlength{\tabcolsep}{2pt}
\renewcommand{\arraystretch}{1.08}
\begin{tabularx}{\columnwidth}
{@{}l*{4}{>{\centering\arraybackslash}X}@{}}
\toprule
Conditioning & Layout & Interaction & Motion & Avg. \\
\midrule
Text & 11.46 & 76.30 & 9.11 & 32.29 \\
\textbf{Sketch (ours)} & \textbf{73.18} & \textbf{80.47} & \textbf{70.31} & \textbf{74.65} \\
\midrule
\textcolor{teal!70!black}{$\Delta$ (pp)}
& \textcolor{teal!70!black}{+61.72}
& \textcolor{teal!70!black}{+4.17}
& \textcolor{teal!70!black}{+61.20}
& \textcolor{teal!70!black}{\textbf{+42.36}} \\
\bottomrule
\end{tabularx}
\end{table}

\begin{figure}[H]
\centering
\begingroup
\setlength{\tabcolsep}{0pt}
\newcommand{\controlframe}[4]{%
  \includegraphics[viewport={#1 #2 #3 #4},clip,width=0.105\textwidth,height=0.0752\textwidth]{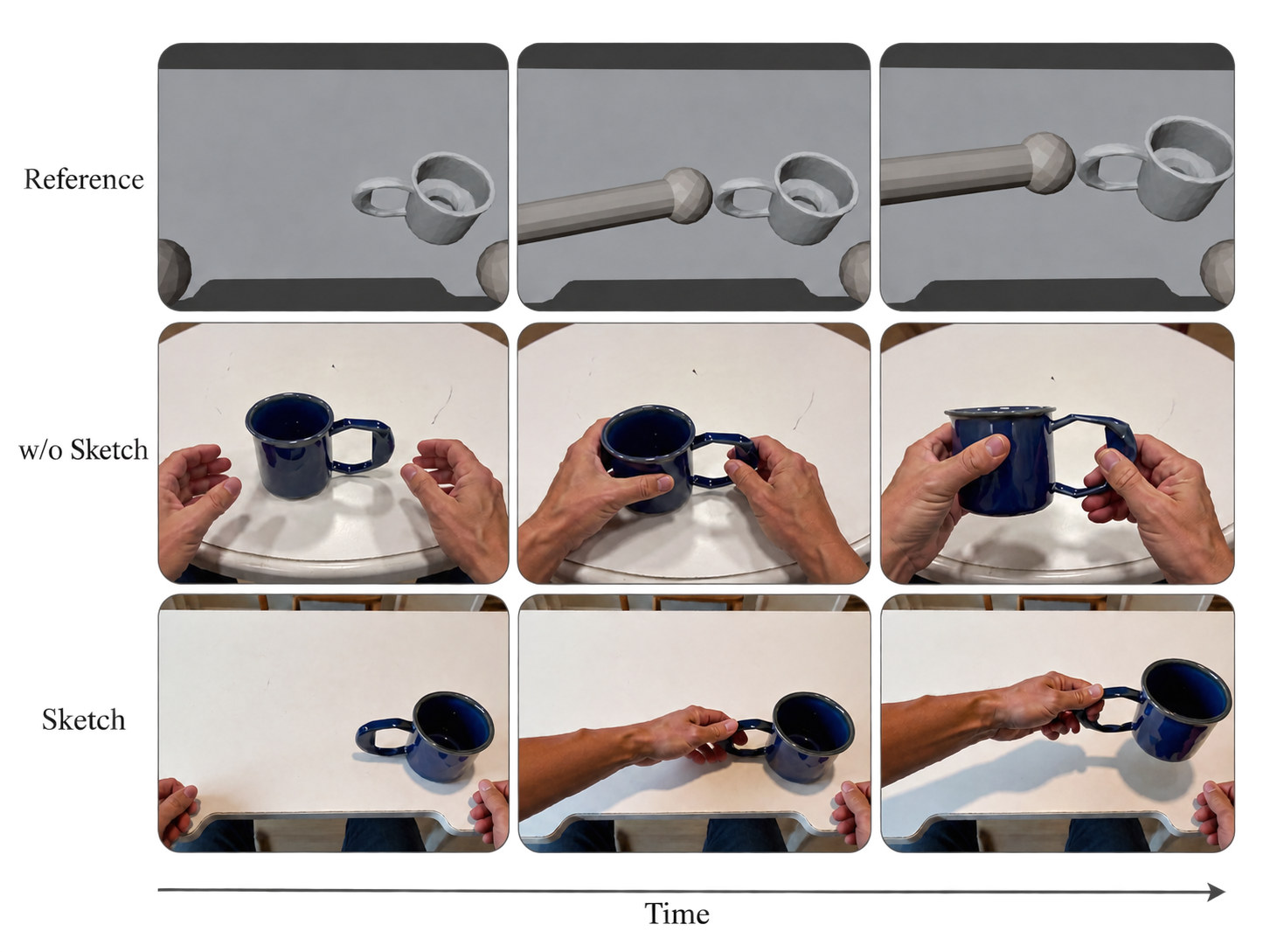}%
}
\begin{tabular*}{\textwidth}{@{\extracolsep{\fill}}*{9}{c}@{}}
\multicolumn{3}{c}{\small Text only} &
\multicolumn{3}{c}{\small 3D sketch reference} &
\multicolumn{3}{c}{\small Sketch-guided video} \\[2pt]
\controlframe{190}{433}{574}{708} &%
\controlframe{603}{433}{986}{708} &%
\controlframe{1016}{433}{1402}{708} &%
\controlframe{190}{752}{574}{1027} &%
\controlframe{603}{752}{986}{1027} &%
\controlframe{1016}{752}{1402}{1027} &%
\controlframe{190}{123}{574}{398} &%
\controlframe{603}{123}{986}{398} &%
\controlframe{1016}{123}{1402}{398}
\end{tabular*}
\endgroup
\caption{Mug-grasp generation with text conditioning, the 3D sketch reference, and sketch guidance. Each group shows three frames progressing from left to right in time.}
\label{fig:control-comparison}
\end{figure}

\par\medskip\noindent
\begin{minipage}{\linewidth}
After DTW alignment, we compare projected sketch object masks with video
object masks over valid frames from 60 sampled trajectories. Their mean IoU
is \textbf{0.766}, and their centers differ by \textbf{1.74\%} of the image
diagonal on average (Fig.~\ref{fig:spatial-alignment} and
Appendix~\ref{app:spatial-correspondence}).

\par\medskip
{\centering
\includegraphics[width=\linewidth]{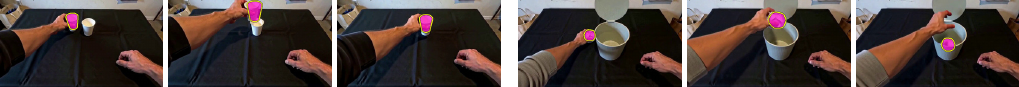}\par
\captionsetup{hypcap=false}
\captionof{figure}{Aligned sketch-object meshes overlaid on video frames for
cup stacking (left three) and paper disposal (right three). Frames progress
from left to right within each task.}
\label{fig:spatial-alignment}
}

\end{minipage}
\par\smallskip
The sketch can also encode a corrective action or a sequence of subgoals.
Figure~\ref{fig:recovery-demo} shows demonstrations that reapproach a tipped
cup or realign a key with its slot. Figure~\ref{fig:long-task-demo} shows how
successive sketch stages specify intermediate object states for drawer
loading and burger assembly.


\begin{figure}[H]
\centering
\begin{subfigure}{\textwidth}\centering
\includegraphics[width=.90\linewidth]{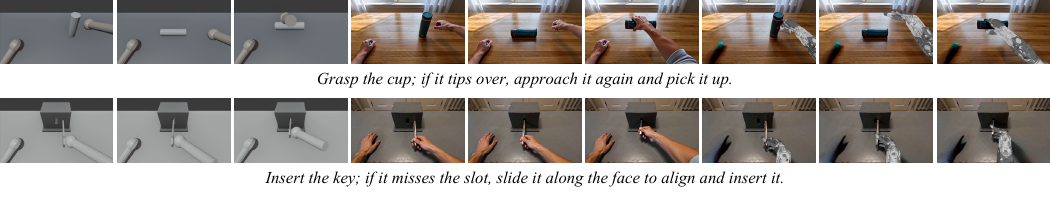}
\caption{Recovery demonstrations.}\label{fig:recovery-demo}
\end{subfigure}
\par\vspace{2pt}
\begin{subfigure}{\textwidth}\centering
\includegraphics[width=.90\linewidth]{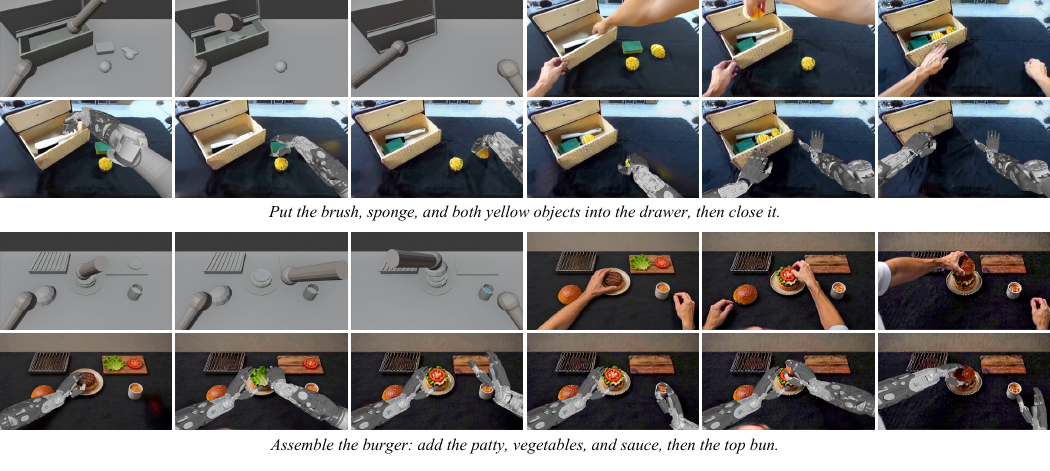}
\caption{Long-task demonstrations.}\label{fig:long-task-demo}
\end{subfigure}
\caption{Corrective and multi-stage demonstrations.
(a) Cup regrasping and key realignment, with sketch, human, and robot frames from left to right.
(b) Drawer loading and burger assembly, with sketch and human frames above robot keyframes.
Frames progress in time within each sequence and are selected independently across videos.}
\label{fig:long-task-recovery}
\end{figure}

\Needspace{3\baselineskip}
\noindent\textbf{Trajectory Replay.}
Sketch achieves 40.3\% replay success over 72 cases, compared with
18.1\% for Do as I Do, a gain of 22.2 percentage points
(Table~\ref{tab:main-results}). Success improves across all three task categories.
The sketch specifies an approach path, and grasp refinement uses the
retained geometry to place the robot's fingers on the intended region.

\begin{table}[H]
\centering
\caption{Trajectory replay success rates (\%) over 72 cases.}
\label{tab:main-results}
\small
\setlength{\tabcolsep}{1pt}
\renewcommand{\arraystretch}{1.08}
\begin{tabular*}{\columnwidth}{@{\extracolsep{\fill}}lcccc@{}}
\toprule
Method & Pick \& place & Functional grasp & Manipulation & Avg. \\
\midrule
RIGVid~\cite{rigvid} & 8.3 & 4.2 & 12.5 & 8.3 \\
DexImit~\cite{deximit} & 12.5 & 16.7 & 0.0 & 9.7 \\
Do as I Do~\cite{doasido} & 20.8 & 12.5 & 20.8 & 18.1 \\
\textbf{Sketch (ours)} & \textbf{45.8} & \textbf{25.0} & \textbf{50.0} & \textbf{40.3} \\
\midrule
\textcolor{teal!70!black}{$\Delta$ (pp)}
& \textcolor{teal!70!black}{+25.0}
& \textcolor{teal!70!black}{+8.3}
& \textcolor{teal!70!black}{+29.2}
& \textcolor{teal!70!black}{\textbf{+22.2}} \\
\bottomrule
\end{tabular*}
\end{table}


\noindent\textbf{Closed-loop Policy Generalization.}
Sketch leads on all three splits, with 22.04\% overall success versus
13.82\% for Phantom (Table~\ref{tab:generalization}). Its success drops
more on unseen objects than on unseen layouts, suggesting that changes
in object geometry and appearance pose the greater challenge.
Figure~\ref{fig:rollout-qualitative} shows example rollouts.
Sketch pairs RGB observations with robot states, actions, and instructions
to train $\pi_{0.5}$ for both simulation and real-robot execution.

\begin{table}[H]
\centering
\caption{Closed-loop policy success rates (\%). Seen denotes seen objects and layouts. }
\label{tab:generalization}
\small
\setlength{\tabcolsep}{2pt}
\renewcommand{\arraystretch}{1.08}
\begin{tabularx}{\columnwidth}{@{}l*{3}{>{\centering\arraybackslash}X}c@{}}
\toprule
Method & Seen & Unseen layouts & Unseen objects & Avg. \\
\midrule
DexImit~\cite{deximit} & 5.21 & 9.38 & 4.46 & 6.25 \\
Phantom~\cite{phantom} & 15.63 & 14.58 & 11.61 & 13.82 \\
\textbf{Sketch (ours)} & \textbf{26.04} & \textbf{23.96} & \textbf{16.96} & \textbf{22.04} \\
\midrule
\textcolor{teal!70!black}{$\Delta$ (pp)}
& \textcolor{teal!70!black}{+10.41}
& \textcolor{teal!70!black}{+9.38}
& \textcolor{teal!70!black}{+5.35}
& \textcolor{teal!70!black}{\textbf{+8.22}} \\
\bottomrule
\end{tabularx}
\end{table}


\par\medskip\noindent
\begin{minipage}{\linewidth}
\centering
\captionsetup{type=figure,hypcap=false}
\includegraphics[width=\linewidth]{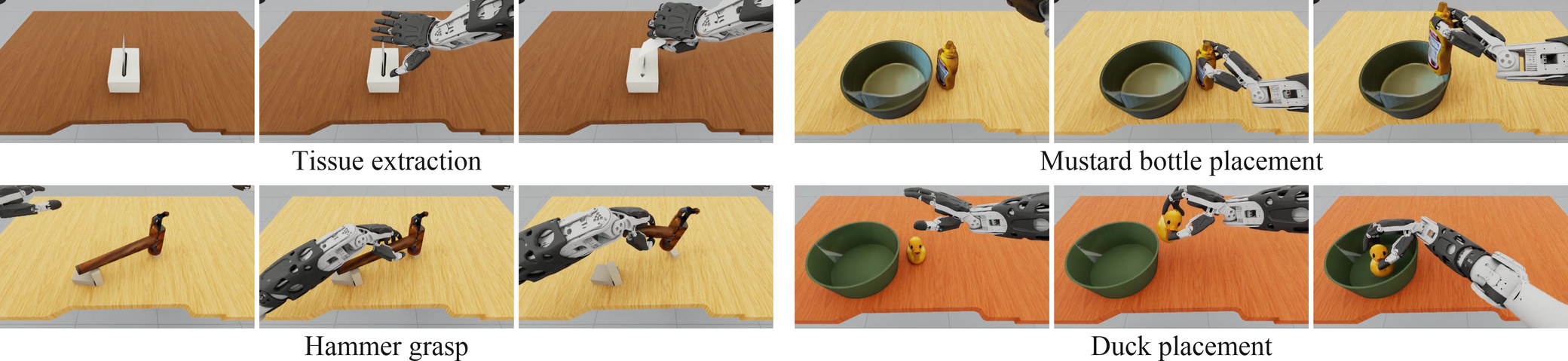}
\caption{Simulated Sketch policy rollouts. Each task shows three frames in time order.}
\label{fig:rollout-qualitative}
\end{minipage}
\par\medskip

\noindent\textbf{Synthetic versus Teleoperated Data.}
At matched dataset size and coverage, teleoperation achieves 37\% success
and Sketch achieves 23\% (Table~\ref{tab:data-comparison}). Expanding Sketch
from 216 to 648 demonstrations and covering more layouts raises success to
41\%. All five tasks improve with the expanded dataset, and three surpass
teleoperation. Teleoperation still leads on measuring-cup pickup and cup
stacking.

\begin{table}[H]
\centering
\caption{Physical-robot policy success. Sketch ($\times$3) uses three times as many demonstrations.}
\label{tab:data-comparison}
\small
\setlength{\tabcolsep}{1.5pt}
\renewcommand{\arraystretch}{1.08}
\begin{tabularx}{\columnwidth}
{@{}l*{6}{>{\centering\arraybackslash}X}@{}}
\toprule
Method
& \shortstack{Brush\\pickup} & \shortstack{Measuring\\cup pickup}
& \shortstack{Cup\\stacking} & \shortstack{Water\\pouring}
& \shortstack{Trash\\disposal} & Avg. \\
\midrule
Teleop. & 9/20 & \textbf{10/20} & \textbf{5/20} & 7/20 & 6/20 & 37\% \\
Sketch & 7/20 & 5/20 & 1/20 & 4/20 & 6/20 & 23\% \\
Sketch ($\times$3) & \textbf{13/20} & 7/20 & 3/20 & \textbf{9/20} & \textbf{9/20} & \textbf{41\%} \\
\bottomrule
\end{tabularx}
\end{table}

\subsection{Ablation Studies}

We examine temporal alignment, hand-object interaction refinement,
and robot motion refinement.
Detailed metric definitions and sample counts are provided in
Appendix~\ref{app:metrics}.

\noindent\textbf{Hand-object Interaction Refinement.}
We compare Sketch with raw HaWoR~\cite{hawor} estimates (w/o refine.)
and refinement without temporal alignment (w/o DTW).
Refining the raw estimates against the sketch surfaces reduces the
contact gap and penetration (Table~\ref{tab:hoi-ablation}). Without DTW,
hand poses can be matched to object states from a different phase of the
interaction, which weakens these geometric constraints. The full method
also reduces acceleration, indicating smoother reconstructed hand motion.

\par\medskip\noindent
\begin{minipage}{\columnwidth}
\centering
\captionsetup{hypcap=false}
\captionof{table}{Hand-object reconstruction ablation.}
\label{tab:hoi-ablation}
\small
\setlength{\tabcolsep}{3pt}
\renewcommand{\arraystretch}{1.05}
\begin{tabularx}{\columnwidth}
{@{}l*{3}{>{\centering\arraybackslash}X}@{}}
\toprule
Setting
& \shortstack{Contact\\(mm) $\downarrow$}
& \shortstack{Penetration\\(mm) $\downarrow$}
& \shortstack{Accel.\\(m/s$^2$) $\downarrow$} \\
\midrule
w/o refine.
& 55.05 & 4.75 & 5.19 \\
w/o DTW & 19.74 & 3.96 & 2.91 \\
Sketch & \textbf{16.74} & \textbf{3.41} & \textbf{2.81} \\
\bottomrule
\end{tabularx}
\end{minipage}
\par\medskip

\noindent\textbf{Robot Motion Refinement.}
Both settings use the same HOI-refined human motion: Retargeting
transfers it directly to the robot, while Sketch additionally refines
grasp acquisition and robot motion.
Sketch improves replay success over 96 cases (Table~\ref{tab:robot-ablation}).
On the eligible geometry subsets, penetration decreases while mean contact
distance increases slightly. Contact distance alone therefore gives an
incomplete picture of execution quality.

\par\medskip\noindent
\begin{minipage}{\columnwidth}
\centering
\captionsetup{hypcap=false}
\captionof{table}{Robot motion refinement ablation.}
\label{tab:robot-ablation}
\small
\setlength{\tabcolsep}{3pt}
\renewcommand{\arraystretch}{1.05}
\begin{tabularx}{\columnwidth}
{@{}l*{3}{>{\centering\arraybackslash}X}@{}}
\toprule
Setting
& \shortstack{Contact\\(mm) $\downarrow$}
& \shortstack{Penetration\\(mm) $\downarrow$}
& \shortstack{Success\\(\%) $\uparrow$} \\
\midrule
Retargeting & \textbf{18.95} & 12.56 & 15.63 \\
Sketch & 20.05 & \textbf{7.57} & \textbf{39.58} \\
\bottomrule
\end{tabularx}
\end{minipage}
\par\medskip

\endgroup

\subsection{Token Cost of Sketch Construction}
\label{sec:experiment-cost}
With GPT-6.1 Sol (medium), Real2Sim + Planning completes \textbf{5/10}
tasks under a 400k-token planning limit, averaging \textbf{302.7k}
tokens per task versus \textbf{19.3k} for sketch construction. We use
actual token counts for successful runs and charge the 400k planning limit
plus Real2Sim cost for failed runs.

\subsection{Extension Experiments}
\label{sec:experiment-extensions-additional}
Additional experiments demonstrate data synthesis across robot
embodiments in simulation and extend real-robot evaluation to more
manipulation tasks (Appendix~\ref{app:extensions}).

%% file: sections/conclusion.tex
Sketch uses an editable 3D manipulation plan to guide video generation
and recover robot actions. Coarse object geometry and proxy motion specify
the intended interaction and provide the metric reference for contact
refinement and robot motion synthesis. In our experiments, Sketch improves
control over object layout and motion, raises trajectory replay success,
and generates demonstrations for training policies in simulation and on a
physical robot. Our evaluation focuses on tabletop manipulation, and
execution remains sensitive to contact-estimation errors. Richer scene
observations and execution feedback could help extend Sketch to longer
tasks that require closed-loop correction.

%% file: sections/appendix.tex
\section*{Appendix Contents}
\label{app:contents}

\begingroup
\small
\setlength{\parindent}{0pt}
\setlength{\parskip}{0pt}
\newcommand{\appcontentssection}[1]{%
  \par\addvspace{0.6\baselineskip}%
  \begingroup\bfseries
  \hangindent=2.2em\hangafter=1
  \noindent\hyperref[#1]{%
    \makebox[2.2em][l]{\ref*{#1}}\nameref*{#1}}%
  \nobreak\dotfill\mbox{\hyperref[#1]{\pageref*{#1}}}\par
  \endgroup\nopagebreak[4]}
\newcommand{\appcontentssubsection}[1]{%
  \par\begingroup
  \leftskip=1em\hangindent=2.8em\hangafter=1
  \noindent\hyperref[#1]{%
    \makebox[2.8em][l]{\ref*{#1}}\nameref*{#1}}%
  \nobreak\dotfill\mbox{\hyperref[#1]{\pageref*{#1}}}\par
  \endgroup}

\appcontentssection{app:simulation-benchmark}
\appcontentssubsection{app:simulation}
\appcontentssubsection{app:real-world}
\appcontentssection{app:algorithms}
\appcontentssubsection{app:sketch-construction}
\appcontentssubsection{app:pipeline_dtw}
\appcontentssubsection{app:contact-prediction}
\appcontentssubsection{app:contact-objective}
\appcontentssubsection{app:robot-motion-synthesis}
\appcontentssection{app:baseline-reproduction}
\appcontentssubsection{app:baseline-doasido}
\appcontentssubsection{app:baseline-phantom}
\appcontentssubsection{app:baseline-rigvid}
\appcontentssubsection{app:baseline-deximit}
\appcontentssection{app:metrics}
\appcontentssubsection{app:table2-metrics}
\appcontentssubsection{app:data-cost}
\appcontentssubsection{app:table4-metrics}
\appcontentssubsection{app:table5-metrics}
\appcontentssubsection{app:table6-metrics}
\appcontentssubsection{app:spatial-correspondence}
\appcontentssection{app:extensions}
\appcontentssubsection{app:cross-embodiment}
\appcontentssubsection{app:real-rollout-visualizations}
\endgroup
\medskip
\input{append/a_evaluation_settings}
\input{append/b_algorithms}
\input{append/c_baselines}
\input{append/d_metrics}
\input{append/e_extensions}

%% file: append/a_evaluation_settings.tex
\section{Simulation and Real-World Evaluation Settings}
\label{app:evaluation-settings}
\label{app:simulation-benchmark}
\label{app:benchmark-protocol}

\subsection{Simulation}
\label{app:simulation}

\paragraph{Physics and robot configuration.}
\label{app:simulator}
We use the Adam-U robot in Isaac Sim~\cite{isaacsim} with PhysX~\cite{physx} for physical trajectory replay.
Robot action targets are executed at 24\,Hz after conversion to native
commands, joint-limit clipping, and rate limiting. Objects evolve
through simulated contact rather than prescribed pose playback.
Tissue is represented by passive segmented panels, laptops and drawers
by articulated joints, and pouring by particles and hollow containers.

\paragraph{Task assets.}
\label{app:benchmark-assets}
Figure~\ref{fig:object-sets} shows the simulation assets, with seen and
unseen instances distinguished by color. The benchmark contains 24
task variants involving seen objects: eight pick-and-place object-container pairs,
eight functional-grasp variants, and eight manipulation variants.
The 14 variants involving unseen objects comprise six pick-and-place pairs and one
additional object instance for each of the other eight tasks.

\paragraph{Tasks and success criteria.}
\label{app:task-inventory}
\label{app:simulation-tasks}
Table~\ref{tab:appendix-inventory} summarizes nine tasks spanning
pick-and-place, functional grasp, and manipulation. The inventory
contains 384 authored sketches; these counts are distinct from
evaluation trials. Success is determined from the simulated task state.
Trajectory replay, closed-loop policy evaluation, and the robot-refinement
ablation share the success criteria in
Table~\ref{tab:simulation-success-criteria}.

\par\medskip\noindent
\begin{minipage}{\linewidth}
\centering
\includegraphics[width=.85\linewidth]{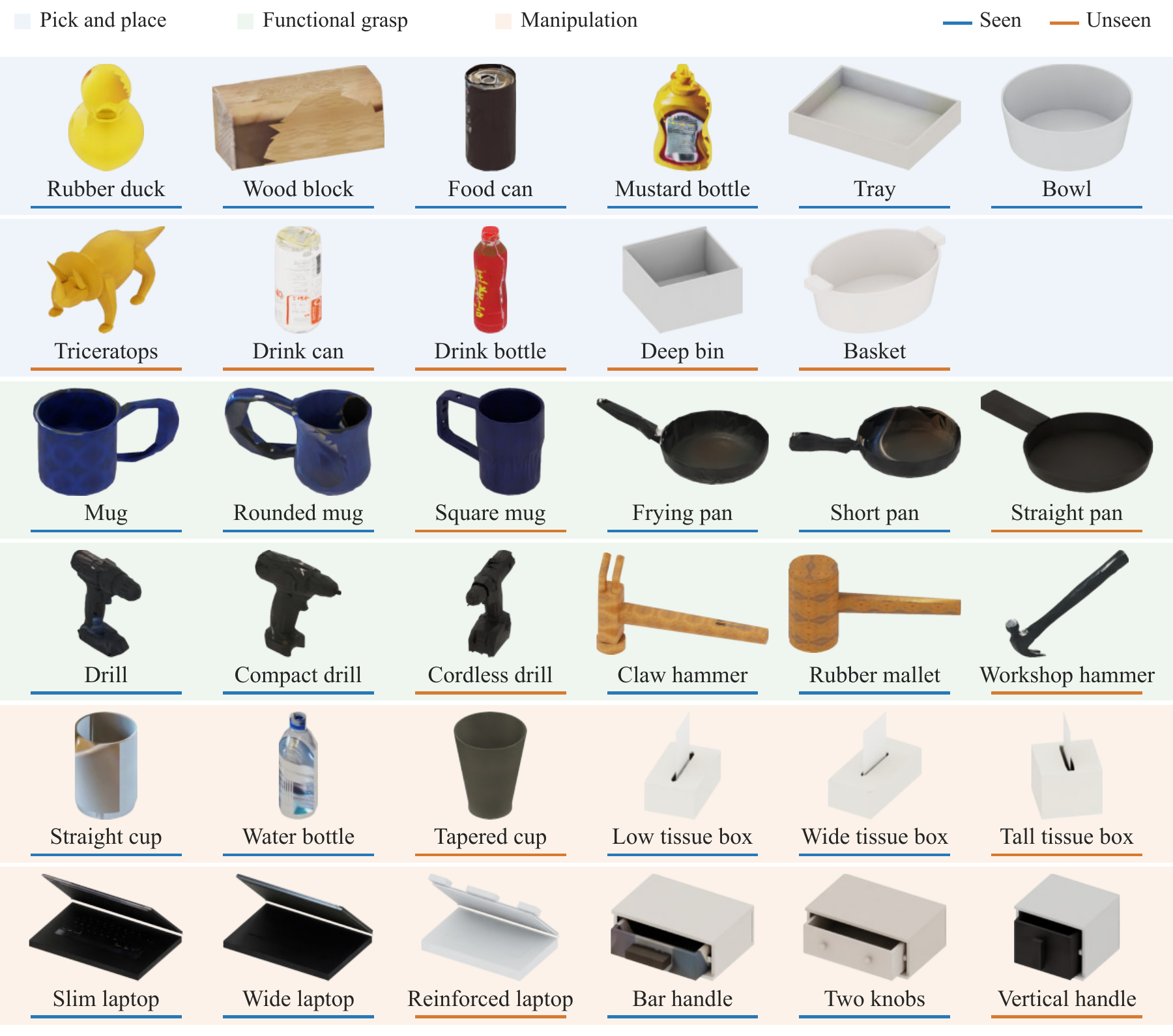}
\captionof{figure}{Simulation object set. Underline colors distinguish seen and unseen instances; background colors indicate task families.}
\label{fig:object-sets}
\label{fig:evaluation-assets}
\end{minipage}
\par\medskip

\par\medskip\noindent
\begin{minipage}{\linewidth}
\centering
\captionof{table}{Simulation tasks and assets.}
\label{tab:simulation-tasks}
\label{tab:appendix-inventory}
\footnotesize
\setlength{\tabcolsep}{4pt}
\renewcommand{\arraystretch}{1.04}
\begin{tabularx}{\linewidth}{@{}l
  >{\hsize=.8\hsize\raggedright\arraybackslash}X
  >{\hsize=1.2\hsize\raggedright\arraybackslash}Xr@{}}
\toprule
Task & Assets & Task goal & Sketches \\
\midrule
\multicolumn{4}{@{}l}{\textit{Pick and place}} \\
Pick and place & Pickup object and target container
  & Lift the object and move it into the target container. & 128 \\
\midrule
\multicolumn{4}{@{}l}{\textit{Functional grasp}} \\
Grasp a cup & Cup with handle
  & Contact the handle and lift the cup. & 32 \\
Grasp a pan & Pan with handle
  & Contact the handle and lift the pan. & 32 \\
Grasp a drill & Drill with grip
  & Contact the grip and lift the drill. & 32 \\
Grasp a hammer & Hammer with handle
  & Contact the handle and lift the hammer. & 32 \\
\midrule
\multicolumn{4}{@{}l}{\textit{Manipulation}} \\
Pour water & Source and receiving containers; particles
  & Lift and tilt the source container over the receiving opening. & 32 \\
Extract a tissue & Tissue box and segmented tissue
  & Completely extract the tissue after hand contact; release is not required. & 32 \\
Close a laptop & Articulated laptop
  & Reach the target lid pose with low residual motion. & 32 \\
Close a drawer & Articulated drawer
  & Reach the target drawer pose with low residual motion. & 32 \\
\midrule
\textbf{Total} & & & \textbf{384} \\
\bottomrule
\end{tabularx}
\end{minipage}
\par\medskip

\paragraph{Layouts and evaluation splits.}
\label{app:benchmark-splits}
\label{app:simulation-layouts}
Figure~\ref{fig:simulation-initialization} shows representative initial scenes.

\par\medskip\noindent
\begin{minipage}{\linewidth}
\centering
\includegraphics[width=.84\linewidth]{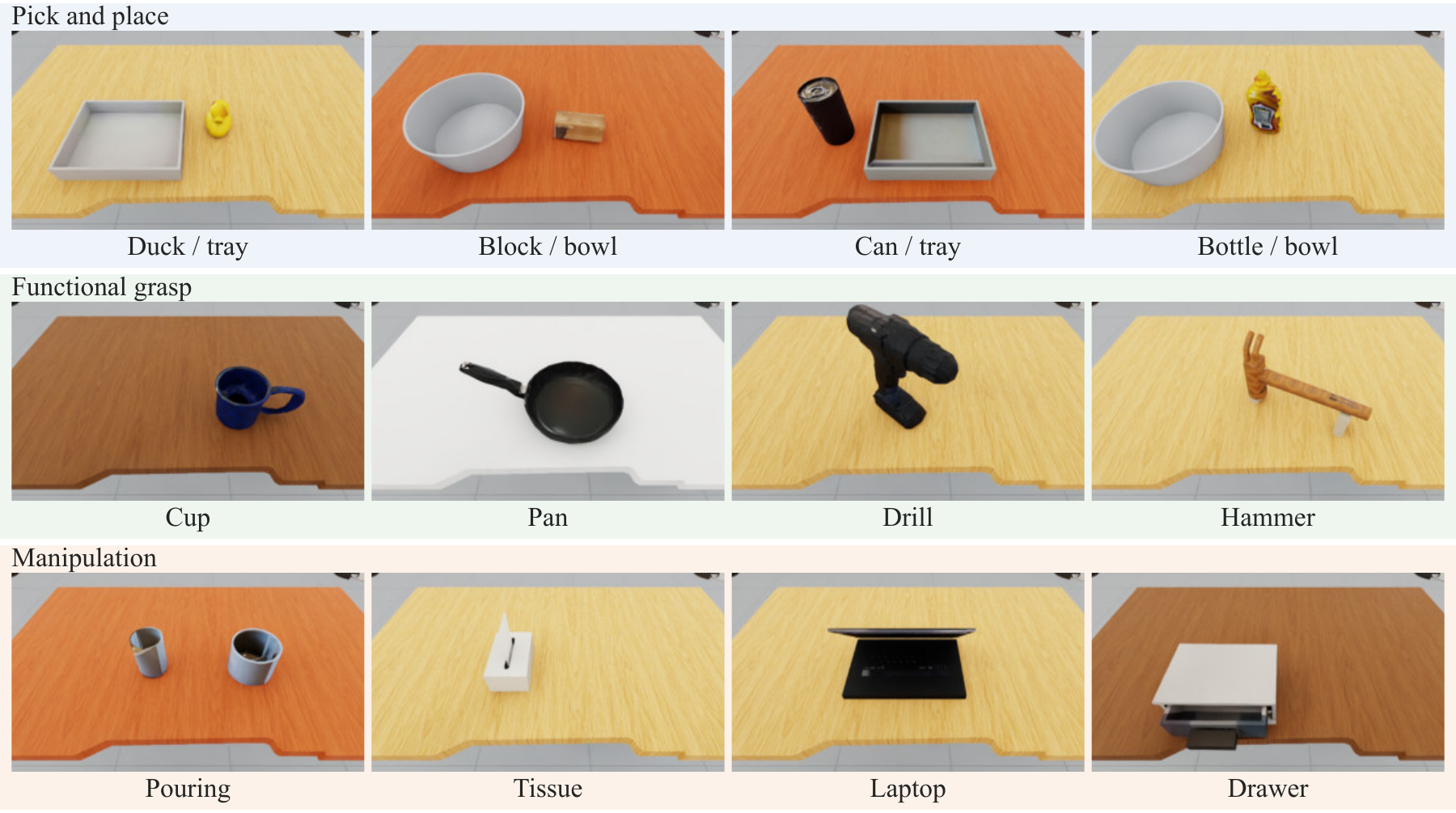}
\captionof{figure}{Representative simulation initializations.}
\label{fig:simulation-initialization}
\end{minipage}
\par\medskip

The primary object or assembly origin is sampled on a 20-cell grid
within a tabletop placement region spanning $x\in[0.35,0.45]$\,m and
$y\in[-0.20,0.20]$\,m in simulator world coordinates.
For pick-and-place, container candidates use $y\in[-0.25,0.25]$\,m.
These regions specify placement origins; the tabletop and object
footprints extend beyond them. For each task,
four cells are randomly held out as unseen layouts; the remaining
16 define the seen layouts. Object placement is expressed in the
simulator world frame. Placement heights are fixed, and object
orientations are randomized within task-feasible ranges.
For pick-and-place, four seen pickup objects
(rubber duck, wood block, food can, and mustard bottle) and two seen
containers give $4\times2\times16=128$ sketches. Each remaining
task uses two seen instances and 16 layouts, giving 32 sketches.
The resulting scene pools contain 384 seen-instance/seen-layout,
96 seen-instance/unseen-layout, 224 unseen-instance/seen-layout,
and 56 unseen-instance/unseen-layout combinations.
The replay comparison uses three seen layouts for each of the 24
task variants (72 cases). The robot-refinement ablation uses a separate
96-case setting. For the 24 variants involving seen objects, policy
evaluation selects four seen layouts per variant (96 cases) and uses
all four held-out layouts per variant (96 cases). It also selects
eight layouts for each of the 14 task variants involving unseen object
instances (112 cases). The held-out object split evaluates generalization to new object
instances. Each case
is evaluated with one rollout, giving 304 policy rollouts per method.

\Needspace{13\baselineskip}
\subsection{Real-World Setup}
\label{app:real-world}
\label{app:real-robot-setup}

\noindent\begin{minipage}[t]{0.67\linewidth}
\vspace{0pt}
\paragraph{Robot and task assets.}
\label{app:real-robot-configuration}
\label{app:real-task-assets}
Figure~\ref{fig:real-robot-assets} shows the Adam-U robot and task objects.
The five main tasks are brush pickup, cup stacking, pouring water into a
bowl, grasping a measuring cup by its handle, and trash disposal into a bin.
The measuring-cup task requires grasping the handle rather than the cup body;
the pouring task uses a bowl as the receiving container. Trash disposal
uses crumpled paper as the manipulated object. For synthetic demonstrations, Sketch samples object positions and yaw
from the reconstructed tabletop, subject to support, camera visibility,
and robot reachability. The feasible region depends on the task and
scene geometry. Real-robot evaluation uses tabletop arrangements
without a seen/unseen layout split.

\end{minipage}\hfill
\begin{minipage}[t]{0.30\linewidth}
\vspace{0pt}
\centering
\includegraphics[width=\linewidth]{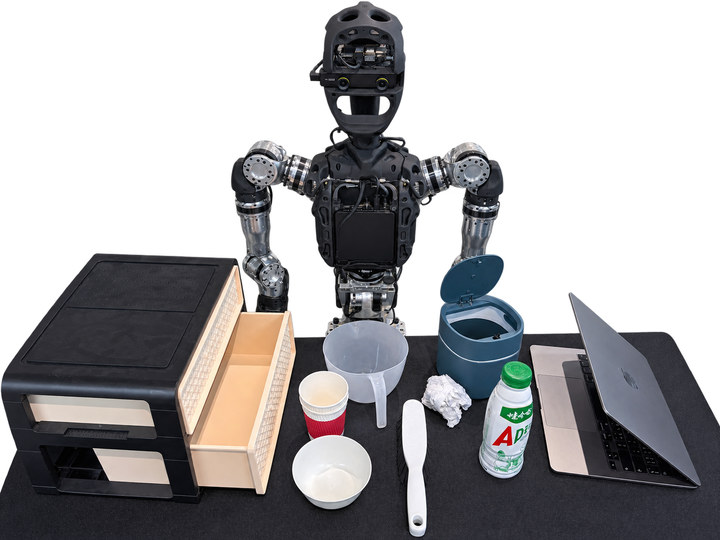}
\captionof{figure}{Real robot and task objects.}
\label{fig:real-robot-assets}
\end{minipage}
\par\medskip

The main-task comparison uses $\pi_{0.5}$ policies with the same training
update budget and evaluation cases across data sources. Each task is
evaluated over 20 trials, and the reported average equally weights the
five task success rates. Data quantities are detailed in
Section~\ref{app:table2-metrics}.

Drawer closure and laptop closure are extension tasks trained and
evaluated separately from the five main tasks. Their results are not
pooled into the five-task comparison.

%% file: append/b_algorithms.tex
\Needspace{12\baselineskip}
\section{Detailed Algorithms}
\label{app:algorithms}
\label{app:pipeline}

The sketch specifies where contact should occur on an object; the generated
video shows how the hand approaches and manipulates it. We describe how we
construct the sketch, bring these two sources into temporal correspondence,
and use them to fit human and robot motion. Section~\ref{app:metric-replay}
describes how we evaluate the resulting trajectories in physical replay.

\subsection{Sketch Construction}
\label{app:sketch-construction}

To specify an interaction before generating its appearance, we represent
objects with coarse meshes and each palm with a moving sphere. The meshes
retain the object dimensions and surfaces needed to plan contact; the
sphere traces the intended hand path without prescribing finger motion.

\paragraph{Metric geometry.}
\label{app:sketch-metric-evidence}
We recover scene dimensions from a registered RGB-D capture using camera
intrinsics $K$ and a camera-to-world transform $(R,t)$. For optical-axis depth $d$ and pixel
$\mathbf p=(u,v,1)^\top$, back-projection gives
\begin{equation}
 \mathbf x_w=R\bigl(d(\mathbf p)K^{-1}\mathbf p\bigr)+t.
 \label{eq:rgbd-backprojection}
\end{equation}
For radial-range depth, the ray $K^{-1}\mathbf p$ is normalized before
scaling. Invalid depth is excluded. Image dimensions and depth units
come from calibration; the original RGB-D grid is preserved.

\paragraph{Geometry and interaction planning.}
The agent builds editable low-poly proxies from RGB-D silhouettes and
metric dimensions, preserving functional surfaces, handles and openings.
Connected parts share an assembly frame; supplied hinge or slide axes
and ranges are retained. The tabletop is a finite horizontal plane.
Measured depth surfaces remain available for checking the proxies.
Neutral materials define the sketch, while RGB-derived appearance
descriptions and image references guide video generation.

Layouts vary tabletop translation and yaw, subject to support and
kinematic reachability. For object contact anchor $\mathbf a$ and outward
normal $\mathbf n$, the palm-proxy center is
$\mathbf b=\mathbf a+0.04\mathbf n$ in metres. A tapered forearm proxy
supports clearance checks. Waypoints specify approach, acquisition,
loaded motion, supported release and withdrawal, with per-phase clearance,
speed and timing constraints. Objects follow their grasp transform until
release. These references are authored before video generation, rather
than adapted from robot demonstrations~\cite{dexmimicgen,demogen}.

\paragraph{Checks and retained references.}
Checks cover placement, support, reachability, sampled palm/forearm and
payload clearance, joint limits and motion rates. Rendered review checks
contact, event order and final state; failures return to the responsible
stage for revision. The camera, meshes, object motion, palm tracks and
event times are retained. Fitting uses the same calibration, with
$\mathbf x_c=R^\top(\mathbf x_w-t)$ mapping world geometry to the camera.

\par\medskip\noindent
\begin{minipage}{\linewidth}
Table~\ref{tab:construction-prompt} summarizes the stage instructions,
which accompany the task, upstream results and any revision findings.

\medskip
\centering
\begingroup
\setlength{\fboxsep}{8pt}
\setlength{\fboxrule}{0.6pt}
\fcolorbox{black!40}{black!3}{%
\begin{minipage}{\dimexpr\textwidth-2\fboxsep-2\fboxrule\relax}
\setlength{\fboxsep}{7pt}%
\noindent\colorbox{black!12}{%
\parbox{\dimexpr\linewidth-2\fboxsep\relax}{%
\color{black}\bfseries Sketch construction prompt}}
\vspace{5pt}

\footnotesize
\renewcommand{\arraystretch}{1.16}
\setlength{\tabcolsep}{6pt}
\begin{tabularx}{\linewidth}{@{}>{\raggedright\arraybackslash}p{0.26\linewidth} X@{}}
\textbf{Scene construction} &
Read the registered RGB-D capture and calibration. Use depth for metric
scale and placement. Identify the support, manipulated object, receiving
surface, and independently moving parts. Preserve functional contact
surfaces, handles, openings, and part connections in simple editable
geometry. Keep connected parts in a shared frame and use untextured
neutral materials. Compare the draft with the capture under the same
camera and inspect an oblique view. \\
\midrule
\textbf{Contact selection} &
Use the functional parts and reachable layout to choose an actual contact
surface, outward normal, operating hand, and approach direction. For a
lift, inspect the usable handle when present. Keep the object anchor
separate from the palm-proxy center, offset by the 40\,mm sphere radius.
Check the projected contact, approach clearance, and inverse kinematics.
Record the selected patch and its observed evidence. \\
\midrule
\textbf{Waypoint and motion planning} &
Start from the requested final state and order approach, grasp, loaded
motion, release, and withdrawal. Assign active and resting hands
explicitly. Keep the approved contacts and support destinations. During
carry, preserve the grasp transform and check the payload as well as both
palm and forearm proxies. Specify per-phase corridors, contact rules, and
motion limits for the compiler to solve and check. \\
\midrule
\textbf{Review and revision} &
Play the complete rendered draft in its calibrated view. Check the opening
pose, approach, visible contact, held motion, supported release, final
state, and withdrawal. Record each finding with a timestamp or frame when
available. For a required revision, identify the earliest responsible
stage and the affected hand, object, or motion phase. \\
\end{tabularx}
\end{minipage}%
}
\endgroup
\captionof{table}{Sketch construction instructions (condensed excerpts).}
\label{tab:construction-prompt}
\end{minipage}
\par\medskip

\label{app:prompt-sketch}
\label{app:prompts}

\paragraph{Video-generation prompt.}
\label{app:prompt-video}
The six-section prompt describes hand actions and end states. The draft
supplies geometry and timing; the first image supplies the photographed
table and opening hands, and an optional second image shows the asset
at its opening pose. For longer tasks, drafts are split
at authored phase boundaries into requests of at most 328 native
24\,Hz frames. Later segments use the preceding generated segment's
final frame as their image reference.

Table~\ref{tab:cup-handle-prompt} gives a shortened version of the emitted
prompt, retaining its reference roles, hand assignment and event times.

\par\medskip
\begin{tcolorbox}[breakable,colback=black!3,colframe=black!40,
  colbacktitle=black!12,coltitle=black,boxrule=.6pt,arc=0pt,
  title={Video prompt example},title after break={Video prompt example (continued)},
  fonttitle=\small\bfseries,fontupper=\footnotesize]
\par\smallskip\noindent\textbf{References and appearance}\hfill{\scriptsize\ttfamily subject\_definitions}\par\nopagebreak[4]
\texttt{<Picture 1>} shows the photographed tabletop without props and
two naturally relaxed bare hands. \texttt{<Picture 2>} shows the
translucent measuring cup and its side handle at the opening scale,
location and orientation. \texttt{<Video 1>} supplies the calibrated
draft and action timing. The cup is milky-white translucent plastic,
with a wide circular mouth and a narrow molded side handle. The handle
joins below the rim and has a free lower end.

\par\smallskip\noindent\textbf{Action summary}\hfill{\scriptsize\ttfamily summary}\par\nopagebreak[4]
The right hand lifts the measuring cup by its handle, puts it back
upright, and returns empty to rest.

\par\smallskip\noindent\textbf{What to preserve}\hfill{\scriptsize\ttfamily retention\_analysis}\par\nopagebreak[4]
Keep the table, background, camera framing and opening hands from
\texttt{<Picture 1>}. Match opening object proportions and placement
from \texttt{<Picture 2>}. Preserve contact timing and object positions
and orientations from \texttt{<Video 1>}.

\par\smallskip\noindent\textbf{Action sequence}\hfill{\scriptsize\ttfamily detailed\_description}\par\nopagebreak[4]
[Shot 1] Maintain one stationary first-person camera with identical
framing and focal length throughout. At the start, both hands are empty
and relaxed above the table. Keep the cup upright, with the upper handle
attached and its lower end free. Cup and handle move together. \par\smallskip 0.000--2.286\,s: The right hand reaches for the side handle, opposing the
thumb and fingertips around its free lower end. The left hand stays relaxed. \par\smallskip 2.286--2.786\,s: Lift the cup by the handle and briefly hold it clear of
the table, keeping the rim level. \par\smallskip 2.786--2.953\,s: Lower the cup onto the same support. Release the handle
after the base is supported. \par\smallskip 2.953--5.542\,s: Open the right hand, clear the handle and return to the
opening pose. The cup stays still; both hands end relaxed above the table.

\par\smallskip\noindent\textbf{Soundscape}\hfill{\scriptsize\ttfamily overall\_soundscape}\par\nopagebreak[4]
Quiet room ambience, a soft finger touch, and a light plastic tap on the
cloth as the cup returns.

\par\smallskip\noindent\textbf{Music}\hfill{\scriptsize\ttfamily non\_diegetic\_music}\par\nopagebreak[4]
None.
\end{tcolorbox}
{\captionsetup{hypcap=false}
\captionof{table}{Video prompt example.}
\label{tab:cup-handle-prompt}}
\par\medskip

\subsection{Temporal Alignment}
\label{app:pipeline_dtw}
The generated hand can follow the sketched path yet reach the object
earlier or later than the sphere. We match their trajectories in the image
plane to select the sketch object pose corresponding to each video frame.

\paragraph{Matching features.}
Let $\tau_{\mathrm{mano}}=(\mathbf p_i^h)_{i=1}^{N}$ be the
image-plane palm trajectory from raw human estimates, and let
$(\mathbf p_j^w)_{j=1}^{M}$ be the projected sketch-sphere trajectory. For each hand,
we smooth these two-dimensional matching features and normalize each trajectory
using its 5th--95th percentile extent. This feature processing does not alter the
underlying MANO estimates or video frames. Let $\mathbf z$, $\mathbf d$, and $m$
denote normalized position, unit motion direction, and a soft motion-confidence
weight. The per-hand cost is
\begin{equation}
 c_{ij}=\min\!\left\{\rho(\|\mathbf z_i^h-\mathbf z_j^w\|_2),3\right\}
 +\frac{0.18}{2}m_i^h m_j^w
       (1-\mathbf d_i^{h\top}\mathbf d_j^w),
 \label{eq:pipeline_dtw_cost}
\end{equation}
where $\rho$ is the Huber penalty with unit transition. Costs are averaged over
eligible hands, weighted by authored motion extent. Missing human observations
receive a constant matching cost.

\paragraph{Constrained correspondence.}
For normalized times $u_i=(i-1)/(N-1)$ and $v_j=(j-1)/(M-1)$, with $N,M>1$, we add
$0.04((u_i-v_j)/0.30)^2$ and restrict the DTW path to $|u_i-v_j|\leq0.30$.
Allowed steps are $(1,1),(1,2),(2,1),(1,3),(3,1)$, with fixed start/end points.
The recurrence is
\begin{equation}
 D_{ij}=\min_{(a,b)\in\mathcal S}
 \left[D_{i-a,j-b}+\frac{a+b}{2}\bar c_{ij}^{a,b}
                  +0.035|a-b|\right],
 \label{eq:pipeline_dtw_recursion}
\end{equation}
where $\bar c_{ij}^{a,b}$ averages the augmented costs along the step, including
intermediate samples. The start cost is the augmented cost at $(1,1)$;
out-of-bounds and infeasible predecessors have infinite cost. We interpolate the recovered index path onto human frames,
smooth its positive increments, and renormalize them to retain the endpoints.
Rounding gives the monotone integer selection $\phi(i)$. Original authored poses
and mesh vertices are selected at these indices; there is no spatial fitting.
When motion evidence is insufficient, the alignment uses an identity mapping.

\subsection{Visual Tactile Estimation}
\label{app:contact-prediction}
The sketch identifies the intended contact region on the object but leaves
open which parts of the hand touch it in the video. We estimate contact
across the hand surface to guide hand fitting and use frame-level contact
states to identify candidate grasp acquisition and release times.

\paragraph{Video-based contact prediction.}
Pretrained TactoHand~\cite{tactohand} supplies per-vertex contact
probabilities on the 778-vertex MANO mesh at the original HaWoR timestamps.
We use inference only, without tactile sensors or fine-tuning.

\paragraph{Frame-level contact states.}
Let $\pi^h_{i,v}$ denote the predicted probability at MANO vertex $v$
for hand $h$ in source frame $i$. For valid predictions, a binary
contact state is obtained as
\begin{equation}
 c_i^h=\mathbf 1\!\left[\max_v\pi^h_{i,v}\geq\theta_c\right],
 \label{eq:frame-contact-state}
\end{equation}
where $\theta_c$ is a contact-confidence threshold.
Source video, hand estimates, and contact predictions retain the native
24\,Hz timestamps. Alignment reindexes only the sketch geometry and
its interaction intervals.

\paragraph{Contact-evidence availability.}
Contact cues use source frames with valid HaWoR and TactoHand outputs and
$\max_v\pi^h_{i,v}\geq0.5$. Episodes without such evidence are still
exported as training demonstrations.

\paragraph{Event binding.}
Within each authored interaction interval, we aggregate vertex-level
contact probabilities over valid frames and extract connected skin
regions using MANO mesh adjacency. Temporal support selects persistent
regions; continuous supported segments define separate contact events.
Each region binds to the specified object region and interval and
weights Eq.~\eqref{eq:contact-evidence-weight}.

\subsection{Hand-object Interaction Optimization}
\label{app:contact-objective}
\label{app:pipeline_hoi}
A hand can match its image projection while its fingertips remain above
the object surface or penetrate it in 3D. We hold the aligned object poses
fixed and refine the hand so that the predicted skin regions approach the
designated surfaces while preserving agreement with the video.

\paragraph{Weighting the bound contact regions.}
Within each bound region, a vertex contributes according to its predicted
contact probability $p_{i,t}$ and reference skin area $a_i$. Its coverage weight is
\begin{equation}
w_{i,t}=a_i p_{i,t}\,\mathbf 1[p_{i,t}>0.5]\,m_{i,t},
\label{eq:contact-evidence-weight}
\end{equation}
where $m_{i,t}$ marks valid hand, contact-prediction and event inputs. We group vertices by the bound contact event and anatomical skin subpatch, and normalize weights within each active group.

\paragraph{Finite-region surface coverage.}
For a vertex $\boldsymbol\xi_{i,t}$, let $d_{i,t}$ be its signed distance to the object, $g_{i,t}$ its distance to the allowed finite object region, and $c_{i,t}=\mathbf n^H_{i,t}\cdot\mathbf n^O_{i,t}$ its hand/object normal alignment in the object frame. With contact tolerance $\epsilon>0$ and $[x]_+=\max(x,0)$, the implemented dimensionless proximity and normal violations are
\begin{equation}
\begin{split}
v_{i,t}&=\frac{[g_{i,t}-\epsilon]_++[-d_{i,t}]_+}{\epsilon},\\
\eta_{i,t}&=\frac{[c_{i,t}+\kappa]_+}{1+\kappa},\qquad
\kappa=2^{-1/2}.
\end{split}
\label{eq:contact-violations}
\end{equation}
For active anatomical groups $\mathcal P_t$ with weights $\bar w_{i,t}=w_{i,t}/\sum_{j\in P}w_{j,t}$ normalized within each group $P$, the unscaled surface coverage energy is
\begin{equation}
\begin{aligned}
L_{\rm surf}={}&\sum_t\frac{1}{|\mathcal P_t|}
\sum_{P\in\mathcal P_t}\sum_{i\in P}\bar w_{i,t}\,\times{}\\
&\left[2\bigl(\sqrt{1+v_{i,t}^2}-1\bigr)+\eta_{i,t}^2\right].
\end{aligned}
\label{eq:surface-coverage-loss}
\end{equation}
The energy encourages contact with the selected region, opposing normals and low penetration; invalid frames are excluded. Closed meshes support signed-volume penalties, while open surfaces provide surface-distance constraints.

\paragraph{Optimization objective.}
In addition to the surface coverage energy in Eq.~\eqref{eq:surface-coverage-loss}, the fitting merit combines image residuals, material-contact maintenance and side constraints, penetration and support penalties, anatomical constraints, temporal regularization, and a hand-scale prior. At stage $r$ we write these residual families schematically as
\begin{equation}
\begin{aligned}
L^{\rm HOI}_r={}&\lambda_{\rm surf}^{(r)}L_{\rm surf}
 +L_{\rm image}+L_{\rm hold}\\
 &+L_{\rm geometry}+L_{\rm anatomy}\\
 &+\lambda_{\rm time}^{(r)}L_{\rm time}+L_{\rm scale}.
\end{aligned}
\label{eq:pipeline_hoi_objective}
\end{equation}
In the compact grouping of Eq.~\eqref{eq:method-hoi-objective},
$L_{\rm contact}=\lambda_{\rm surf}^{(r)}L_{\rm surf}+L_{\rm hold}$,
and $L_{\rm reg}=L_{\rm geometry}+L_{\rm anatomy}
+\lambda_{\rm time}^{(r)}L_{\rm time}+L_{\rm scale}$;
$L_{\rm image}$ is unchanged.
Contact terms use bound observations; scale is frozen after the coarse
stages, and final-stage motion regularization is stronger.

\paragraph{Coarse-to-fine constrained fitting.}
The solver uses four stages. First it aligns the wrist and metric scale with source fingers frozen. Second it approaches the specified contact regions, still preserving source articulation. Third it freezes scale, opens unresolved anatomical finger controls and jointly refines fingers and wrist to acquire contact. Fourth it smooths the constrained motion while protecting acquired material contacts and achieved image alignment. The free variables can be summarized as
\begin{equation}
\mathcal Z_r=
\begin{cases}
\{s_h,\delta\mathbf w_{1:T}\}, & r\in\{1,2\},\\
\{\delta\mathbf w_{1:T},\delta\boldsymbol\alpha_{1:T}\}, & r\in\{3,4\}.
\end{cases}
\label{eq:hoi-active-variables}
\end{equation}
Articulation bounds constrain increments from the observed pose. Temporal regularization acts on corrections in the coarse stages and on actual motion in the fine stages, with a fixed 100 ms time scale. Finger-angle acceleration is normalized separately from rigid wrist motion.

\paragraph{Acceptance and solver settings.}
Candidate acceptance protects achieved absolute, fingertip and root-relative image-error groups per finger. For finger $f$ and group $g$, let $e_{f,g,t,j}$ denote the projected error at valid frame-joint pairs $(t,j)\in\mathcal V_{f,g}$; the tip group contains only the fingertip. The feasibility statistic is
\begin{equation}
E_{f,g}=Q_{0.95}\!\left(\{\|e_{f,g,t,j}\|_2\}_{(t,j)\in\mathcal V_{f,g}}\right).
\label{eq:hoi-image-feasibility}
\end{equation}
The target $\epsilon_{\rm img}$ is 15 pixels.
A group is considered achieved when $E_{f,g}\leq\epsilon_{\rm img}$. These targets come from source HaWoR~\cite{hawor} projections; independent RGB estimates provide a separate check.

The contact surface tolerance is $\epsilon=3$\,mm. The clip-level hand scale is bounded by $s_h\in[0.8,1.2]$.
The four stages allow at most 12, 16, 22 and 10 updates, respectively.
It stops a stage early after three consecutive iterations without an
accepted update or scale improvement.
Stages share geometry and bindings and initialize from the preceding
solution. Damped updates with line search preserve acquired contacts
and achieved image alignment.

\paragraph{Table clearance.}
A soft penalty discourages the hand from passing below the authored table.
The table is represented by its finite top-face triangles extruded downward,
so openings remain open. At each valid frame, the residual uses the 16
vertices with greatest penetration depth $d^{\rm table}_{i,t}$:
\begin{equation}
 r^{\rm table}_{i,t}
 =\frac{[d^{\rm table}_{i,t}-0.003]_+}{0.003}.
 \label{eq:hoi-table-residual}
\end{equation}
Distances are in metres. This term belongs to $L_{\rm geometry}$ and is a
soft objective. The object geometry,
camera and source timestamps remain fixed throughout fitting.

\subsection{Robot Grasp Optimization and Trajectory Synthesis}
\label{app:robot-motion-synthesis}
Following the human wrist trajectory alone can leave the robot fingers
short of the intended contact because the two hands differ in shape and
reach. We use the recovered hand pose to initialize a robot grasp, fit
the robot fingers to the object, and plan the approach and subsequent
motion around that contact pose.

\paragraph{Contact-pose initialization.}
\label{app:retargeting}
For each authored interaction, valid tactile events provide candidate
acquisition and release times. Object departure and fingertip proximity
refine acquisition; sustained valid absence of tactile contact guides
release. If no detected event overlaps the authored interval, the valid
frame with greatest mean probability over its 40 highest-probability
vertices supplies a contact candidate.

At acquisition, the human four-MCP centroid and palm orientation define
robot palm targets through the calibrated camera-to-robot transform.
Observed finger bending and thumb motion initialize the registered robot
drivers. Bound hand-skin regions supply contact locations, normals and
participation weights on the native robot surfaces. Nine bounded joint
seeds are constructed around this reference.

\paragraph{Grasp optimization.}
\label{app:pipeline_grasp}
\label{app:sketch-roi}
\label{app:robot-grasp}
At acquisition frame $g$, let $\mathbf q$ contain independent arm and hand
joints, and let $\mathbf q_0$ be the human-derived initialization.
Forward kinematics provides native surface points $\mathbf p_k(\mathbf q)$
and normals $\mathbf n_k(\mathbf q)$. The bound contact evidence determines
object targets $\mathbf a_k$, normals $\boldsymbol\nu_k$ and participation
weights $w_k$. The residual families can be grouped as
\begin{equation}
\begin{split}
 \min_{\mathbf q\in\mathcal Q}\quad
 &E_{\rm human}(\mathbf q,\mathbf q_0)\\
 &+\sum_k w_k\left[
 \lambda_p\|\mathbf p_k(\mathbf q)-\mathbf a_k\|_2^2
 +\lambda_n\|\mathbf n_k(\mathbf q)+\boldsymbol\nu_k\|_2^2\right]\\
 &+E_{\rm surface}(\mathbf q)+E_{\rm clearance}(\mathbf q).
\end{split}
\label{eq:pipeline_grasp}
\end{equation}
$E_{\rm human}$ groups palm-pose, finger-geometry and driver-reference
residuals. $E_{\rm surface}$ includes native contact-surface support and
object-distance terms. $E_{\rm clearance}$ covers sampled robot geometry
against the target, table and fixtures. Joint bounds and mimic couplings
are enforced by $\mathcal Q$. Targets may be adjusted within a 1\,cm
neighborhood on the object surface; thin or open surfaces use the
corresponding surface-distance interpretation.

The solver first registers the human-derived pose and then refines contact
and clearance using damped least-squares updates with line search.
After optimizing each candidate, it selects among those satisfying sampled
clearance by the smallest shared
soft objective. If none satisfies clearance, it selects the smallest
clearance violation, breaking ties by objective value and recording the
remaining violation.

\paragraph{Approach and contact acquisition.}
\label{app:pipeline_trajectory}
\label{app:robot-planning}
The robot approaches the optimized contact location with legal fully open
hand drivers. At this wrist anchor, the arm remains fixed while the fingers
close through 17 base-closure waypoints and 9 compensation waypoints.
The compensation is continuous in observed finger participation, opposing
contact normals and articulation evidence, with a maximum additional bend
of 0.08\,rad. The source-video time is held at acquisition during closure. Sampled target, fixture and finite-table
checks cover the open arrival and closure states.

\paragraph{Human wrist motion reference.}
Let $H_i$ be the smoothed human wrist pose and $F(\mathbf q_g)$ the
optimized robot palm pose at acquisition frame $g$, both expressed in
the source camera frame. The human-motion reference is
\begin{equation}
 F_i^{\mathrm{ref}}=H_iH_g^{-1}F(\mathbf q_g).
 \label{eq:pipeline_wrist_delta}
\end{equation}
Translations and sign-consistent quaternions are smoothed before relative
motion is computed. Ordered inverse kinematics transfers the reference
outward from the solved contact anchor. Observed finger changes are
anchored to the optimized contact configuration.

\paragraph{Path checks and retiming.}
Approach and task paths are checked against the target object, fixtures
and finite tabletop. Local corrections preserve contact and boundary
anchors. Independent-joint limits include dependent mimic-joint bounds.
Intended terminal contact is treated separately from unintended penetration.
Shape-preserving joint interpolation and bounded retiming enforce motion
limits. The resulting monotone source-time map records all inserted
transitions and holds.

\paragraph{Synchronization and rendering.}
\label{app:execution-synchronization}
At 24\,Hz, configuration $\mathbf q_t$ is composited with the inpainted
source frame and aligned object geometry selected by monotone map
$\rho(t)$. Shared camera calibration and robot/scene/object depths determine
visibility. Inserted approach and closure steps may hold source time fixed.

\paragraph{Episode representation and export.}
\label{app:episode-export}
Each episode pairs the rendered observation at $\mathbf q_t$ with the same
joint state, the next-configuration action target $\mathbf q_{t+1}$ and the
task instruction. The episode retains source-time mapping and retimed commands; these are
planned kinematics, with physical execution evaluated separately.

%% file: append/c_baselines.tex
\Needspace{16\baselineskip}
\section{Baseline Reproduction Details}
\label{app:baseline-reproduction}

For simulation policy evaluation, Sketch uses $\pi_{0.5}$~\cite{pi05},
Phantom uses RGB Diffusion Policy~\cite{diffusionpolicy}, and DexImit uses
point-cloud DP3~\cite{dp3}. We compare complete pipelines on the same evaluation
cases and success criteria.

\par\noindent
\begin{minipage}{\linewidth}
\subsection{Do as I Do}
\label{app:baseline-doasido}
We adapt Do as I Do's~\cite{doasido} video-based hand-object tracking
and trajectory optimization to Adam-U. Tracking references are aligned
in scale, gravity direction, and initial pose.

\par\smallskip{\centering\small
\captionof{table}{Do as I Do implementation settings.}
\begin{tabularx}{\linewidth}{@{}lX@{}}\toprule
Component & Setting \\
\midrule
Planning model & Native MuJoCo~\cite{mujoco} robot, object, and contact model \\
Optimization variables & Active-side 7-DoF arm and 6-DoF hand actuation \\
Inactive side & Holds the 13-dimensional initially observed joint state \\
Objective & Motion tracking dominates; contact reward is zero and in-hand perturbation is inactive \\
Geometry and alignment & GT-assisted static geometry, pose, and goal alignment \\
Native execution & Joint and velocity limits, continuous initial-state transition, and full control timeline \\
\bottomrule\end{tabularx}\par}
\end{minipage}
\par\smallskip

\par\noindent
\begin{minipage}{\linewidth}
\subsection{Phantom}
\label{app:baseline-phantom}
Phantom~\cite{phantom} uses the same sketch-guided human videos as
Sketch, with its own reconstruction, retargeting, and video-editing
pipeline. It omits Sketch's subsequent hand-object and robot motion
refinement and trains an image-conditioned Diffusion Policy from
random initialization.

\par\smallskip{\centering\small
\captionof{table}{Phantom implementation settings.}
\begin{tabularx}{\linewidth}{@{}lX@{}}\toprule
Component & Setting \\
\midrule
Video processing & HaWoR $\rightarrow$ SAM2.1~\cite{sam2} $\rightarrow$ E2FGVI-HQ~\cite{e2fgvi} $\rightarrow$ robot overlay \\
Smoothing & Gaussian processes for position and width; Gaussian SLERP for orientation \\
Hand mapping & One-dimensional closure synergy per hand with native mimic constraints \\
Grasp and release & Hand-width hysteresis with temporal confirmation \\
Transition & Continuous ramp over eight source-frame intervals \\
Retargeting & Fixed palm grasp frame, dense IK, one initial transition, uniform time scaling \\
Action encoding & 14 arm dimensions in radians and 12 hand-opening dimensions; 1000 denotes fully open \\
Policy input & Two $320\times180$ RGB frames, corresponding states, and one-hot instruction \\
Policy network & ResNet-18 with GroupNorm; conditional 1D U-Net with channels $(512,1024,2048)$ \\
Diffusion and timing & 100-step cosine schedule; 10-step DDIM; 24 Hz; observation/prediction/execution horizons 2/16/8 \\
\bottomrule\end{tabularx}\par}
\end{minipage}
\par\smallskip

\par\noindent
\begin{minipage}{\linewidth}
\subsection{RIGVid}
\label{app:baseline-rigvid}
We adapt RIGVid's~\cite{rigvid} video-derived object-motion tracking
to Adam-U using the grasp and execution settings below.

\par\smallskip{\centering\small
\captionof{table}{RIGVid implementation settings.}
\begin{tabularx}{\linewidth}{@{}lX@{}}\toprule
Component & Setting \\
\midrule
Object tracking & Depth estimation and FoundationPose~\cite{foundationpose} \\
Grasp proposals & Pretrained AnyDexGrasp~\cite{anydexgrasp} candidates, screened for reachability, replace the original AnyGrasp gripper proposals \\
Hand adaptation & Geometric and kinematic mapping from Inspire template to six-actuator Adam-U hand \\
Arm tracking & Native IK with joint and velocity limits \\
Lag handling & Pause source advancement and continue tracking the current target \\
Hand execution & Approach, position-based closure, hold during tracking, and final release \\
Verification lift & Common 8 cm lift \\
Geometry assistance & GT initial geometry, grasp, and goal alignment \\
Robot output & 26-dimensional native joint-position targets; inactive side holds initial state \\
\bottomrule\end{tabularx}\par}
\end{minipage}
\par\smallskip

\par\noindent
\begin{minipage}{\linewidth}
\subsection{DexImit}
\label{app:baseline-deximit}
We adapt DexImit~\cite{deximit} to Adam-U and train a multitask policy
with the official DP3 implementation.

\par\smallskip{\centering\small
\captionof{table}{DexImit implementation settings.}
\begin{tabularx}{\linewidth}{@{}lX@{}}\toprule
Component & Setting \\
\midrule
Grasp synthesis & BODex~\cite{bodex} candidates; task contact region and finger contact depth guide selection \\
Trajectory generation & Native robot adaptation, cuRobo~\cite{curobo} planning, and SAPIEN~\cite{sapien} execution \\
Augmentation & DemoGen~\cite{demogen} spatial augmentation by varying layout position \\
Point clouds & Remove tabletop; deterministic FPS; 512 XYZ points \\
State and action & 26-dimensional native joint angles in radians \\
Policy input & Two consecutive point clouds and corresponding joint states; no task ID or language condition \\
Diffusion and timing & 10-step DDIM; 24 Hz; observation/prediction/execution horizons 2/16/8 \\
\bottomrule\end{tabularx}\par}
\end{minipage}
\par

%% file: append/d_metrics.tex
\section{Evaluation Metrics and Ablation Protocols}
\label{app:metrics}
\label{app:ablation-full}

\subsection{Replay and Closed-Loop Policy}
\label{app:table2-metrics}

We evaluate the synthesized demonstrations through trajectory replay and
closed-loop policy execution, using task success as the common outcome.

\paragraph{Replay and policy aggregation.}
\label{app:metric-replay}

PhysX executes exported targets for all 72 designated replay cases.
The separate robot-refinement ablation uses 96 cases; policy evaluation
uses 96, 96 and 112 rollouts (304 total) across the three splits.
Sketch checks occur during construction; videos and recovered
training demonstrations undergo no downstream filtering or manual
selection. Episodes without valid visual tactile evidence are retained.
Unsuccessful replay remains in the denominator.
Baseline protocols are in Appendix~\ref{app:baseline-reproduction}.

For scheduled evaluation cases $\mathcal E$, let $s_e$ indicate task
success. The success rate is
\begin{equation}
 \mathrm{SR}=\frac{100}{|\mathcal E|}\sum_{e\in\mathcal E}s_e.
 \label{eq:metric-success}
\end{equation}
The main replay average equally weights the pick-and-place, functional
grasping, and manipulation results reported in Table~\ref{tab:main-results}:
\begin{equation}
 \mathrm{Avg}_{\mathrm{replay}}=\frac{1}{3}\sum_{c=1}^{3}\mathrm{SR}_c.
 \label{eq:metric-replay-average}
\end{equation}
Policy generalization reports pooled trial success within each split and
across all three splits:
\begin{equation}
 \mathrm{Avg}_{\mathrm{policy}}=\frac{100}{304}\sum_{s=1}^{3}\sum_{e\in\mathcal E_s}s_e.
 \label{eq:metric-policy-average}
\end{equation}
Each replay group has 24 cases, so its equal-group average is also
the pooled success rate.

\paragraph{Physical-robot evaluation.}
\label{app:table3-metrics}
The physical-robot comparison uses 216 teleoperated demonstrations,
216 Sketch demonstrations, and 648 demonstrations for Sketch ($\times$3).
The first two settings match task and layout coverage; the expanded
Sketch setting increases both demonstration quantity and layout coverage.
All settings use $\pi_{0.5}$ with the same training update budget and
evaluation cases. Each of the five tasks is evaluated over 20 trials,
and Avg. equally weights the five task success rates.

\subsection{Token Cost of Sketch Construction}
\label{app:data-cost}
To compare the cost of constructing an interaction reference, we measure
agent tokens for Sketch and for Real2Sim followed by planning on ten tasks.
Both use GPT-6.1 Sol with medium reasoning. The planning budget is
400k tokens per task; five tasks complete planning. We count actual
planning consumption for successes and the full budget for failures,
adding Real2Sim cost in both cases. This gives a budget-adjusted average
of 302.7k tokens per task, compared with 19.3k for Sketch. This measure
covers reference construction, not full-pipeline runtime.

\subsection{Hand-object Reconstruction}
\label{app:table4-metrics}

We evaluate hand-object reconstruction through contact distance,
penetration and temporal consistency. These measure gaps at predicted
contact regions, geometric conflicts, and motion smoothness, respectively.
The ablation compares raw HaWoR, refinement without DTW, and the full
method on 96 scheduled sequences: four layouts for each of 24 task
variants; 95 have complete inputs for reconstruction evaluation.

\paragraph{Contact and penetration.}
\label{app:metric-hoi}
Human estimates retain their native 24\,Hz timeline; DTW reindexes
only the sketch geometry. All three settings are evaluated against the same fixed object geometry
and poses aligned to the video timeline by DTW, using identical camera
calibration, source-frame indices and common validity masks, without
additional spatial fitting.

For contact distance, the bound MANO vertices from overlapping contact
events are merged and deduplicated within each hand and frame. Vertices
from participating hands are then pooled with equal weight. Camera-frame
vertices are transformed into the reference object's local frame to
compute unsigned nearest-triangle surface distances. Let
$\mathcal E_C^H$ denote eligible episodes, $\mathcal T_e^C$ their sampled
contact frames, and $\mathcal V_{e,t}^C$ the pooled contact vertices.
With all coordinates in meters, contact distance in millimeters is
\begin{equation}
 D_C^H=\frac{1000}{|\mathcal E_C^H|}\sum_{e\in\mathcal E_C^H}
 \frac{1}{|\mathcal T_e^C|}\sum_{t\in\mathcal T_e^C}
 \frac{1}{|\mathcal V_{e,t}^C|}\sum_{v\in\mathcal V_{e,t}^C}
 \operatorname{dist}(v,\partial\mathcal O_{e,t}).
 \label{eq:metric-hoi-contact}
\end{equation}
Bindings use contact probabilities; evaluation weights vertices equally.

Penetration uses the complete vertex sets of participating hands and
original closed, consistently oriented meshes with valid triangles and
nonzero volume. Meshes are evaluated without hole filling or convex-hull
replacement. Let $d_{e,t}$ be signed distance, positive outside the
object, and $\mathcal V_{e,t}$ the participating hand vertices. The
penetration metric in millimeters is
\begin{equation}
 D_P^H=\frac{1000}{|\mathcal E_P^H|}\sum_{e\in\mathcal E_P^H}
 \frac{1}{|\mathcal T_e^P|}\sum_{t\in\mathcal T_e^P}
 \max_{v\in\mathcal V_{e,t}}[-d_{e,t}(v)]_+.
 \label{eq:metric-hoi-penetration}
\end{equation}
Each metric samples at most 24 fixed source frames per sequence:
contact frames lie within the declared contact intervals, whereas
penetration frames span the source trajectory. Excluded frames are not replaced.
Contact uses 85 sequences and 1,963 valid frames; penetration uses
87 sequences and 2,067 valid frames. For both metrics, frames are averaged within each sequence, followed
by an equal-weight average over eligible sequences.

\paragraph{Temporal consistency and alignment.}
\label{app:metric-temporal}
To assess smoothness alongside contact geometry, we measure the
acceleration magnitude of all 21 joints of each valid hand. Let $\mathbf p_{e,t,h,j}$ be camera-frame joint $j$ of hand $h$,
and $(R_{e,t},\mathbf t_{e,t})$ the fixed reference camera-to-world
transform. World-space positions and accelerations are
\begin{equation}
 \begin{aligned}
 \mathbf x_{e,t,h,j}&=R_{e,t}\mathbf p_{e,t,h,j}+\mathbf t_{e,t},\\
 \mathbf a_{e,t,h,j}&=
 \frac{\mathbf x_{e,t+1,h,j}-2\mathbf x_{e,t,h,j}
       +\mathbf x_{e,t-1,h,j}}{\Delta t^2},
 \qquad \Delta t=1/24\;\mathrm{s}.
 \end{aligned}
 \label{eq:metric-hoi-acceleration}
\end{equation}
Let $\mathcal I_e$ contain hand-frame pairs whose three consecutive
source frames have valid, finite joint coordinates in all three
settings. With $\mathcal E_A$ denoting eligible episodes, we report
\begin{equation}
 A=\frac{1}{|\mathcal E_A|}\sum_{e\in\mathcal E_A}
 \frac{1}{|\mathcal I_e|}\sum_{(t,h)\in\mathcal I_e}
 \frac{1}{21}\sum_{j=1}^{21}\|\mathbf a_{e,t,h,j}\|_2.
 \label{eq:metric-hoi-acceleration-average}
\end{equation}
This calculation uses all native frames without interpolation,
subsampling, or additional filtering. The shared mask contains 95
sequences and 35,508 hand-frame triples, giving 745,668 joint-acceleration
samples per setting. Acceleration is reported in m/s$^2$. The w/o DTW setting retains identity
timing during reconstruction; evaluation follows the common reference
and frame selection described above.

\subsection{Robot Motion Refinement}
\label{app:table5-metrics}

To evaluate how the recovered interactions transfer to the robot, we
fix the HOI-refined human motion and compare direct retargeting with
Sketch's additional grasp and motion refinement. This uses a separate
set of 96 paired scenes, with four seen layouts per task variant across
24 variants. Replay covers all 96 pairs; contact and penetration metrics
cover 91 and 40 eligible pairs, respectively.

\paragraph{Robot contact and penetration.}
\label{app:metric-robot}

Human contact vertices are mapped anatomically to material regions of
the native robot hand, with nine surface samples per corresponding
region. Forward kinematics of the saved commands places these samples
in the reference object's local frame. Each sampled source time is matched
to the nearest saved command using its source-time value; ties and duplicate source timestamps
select the last command. Both settings use the same source times within
their shared command coverage and valid contact observations.

Both geometry metrics sample at most 24 frames from the union of the
resolved source contact intervals. Let $\mathcal S_{e,t}^C$ collect the
native contact-region samples, all weighted equally. The contact metric is
\begin{equation}
 D_C^R=\frac{1000}{|\mathcal E_C^R|}\sum_{e\in\mathcal E_C^R}
 \frac{1}{|\mathcal T_e^{R,C}|}\sum_{t\in\mathcal T_e^{R,C}}
 \frac{1}{|\mathcal S_{e,t}^C|}\sum_{x\in\mathcal S_{e,t}^C}
 \operatorname{dist}(x,\partial\mathcal O_{e,t}).
 \label{eq:metric-robot-contact}
\end{equation}
For penetration, $\mathcal S_{e,t}^P$ contains all vertices of the
participating robot hands. The object is the solid union of closed,
consistently oriented native components, with signed distance
$d_{e,t}$ positive outside. The metric is
\begin{equation}
 D_P^R=\frac{1000}{|\mathcal E_P^R|}\sum_{e\in\mathcal E_P^R}
 \frac{1}{|\mathcal T_e^{R,P}|}\sum_{t\in\mathcal T_e^{R,P}}
 \max_{x\in\mathcal S_{e,t}^P}[-d_{e,t}(x)]_+.
 \label{eq:metric-robot-penetration}
\end{equation}
The eligible sets $\mathcal E_C^R,\mathcal E_P^R$ and shared sampled frames
$\mathcal T_e^{R,C},\mathcal T_e^{R,P}$ use episode-wise averaging as above.
Distances are reported in millimeters. Contact uses 1,955 frames and
penetration uses 879; the latter requires closed-solid geometry. The geometric scores use planned configurations and reference object
poses.

\paragraph{Ablation replay protocol.}
\label{app:ablation-replay-protocol}
For the execution test, each complete action sequence is replayed
at 24\,Hz, followed by five control intervals for settling. PhysX uses
a $1/480$\,s timestep, giving 20 physics substeps per control interval.
The solver uses TGS with 64 position iterations and one velocity
iteration. Position targets obey joint and coupled-joint limits, with
a replay-controller target-speed cap of 1.3\,rad/s and an 8\,rad/s$^2$ target-acceleration limit;
stricter native limits take precedence. Objects evolve through contact,
with native robot gravity compensation and no object attachment or
post-reset object-pose updates.

All 96 scenes per setting completed their full sequences. Task success
is determined by the criteria below, shared with the 72-case replay
comparison and the 304 policy rollouts.

For tissue extraction, the box-local interior test is
$|x|<s_x/2$, $|y|<s_y/2$, and $z<s_z+0.001$ in meters, where
$(s_x,s_y,s_z)$ are the box dimensions. For pouring, the source mouth
must satisfy $z_{\mathrm{mouth}}>h_{\mathrm{receiver}}$ and
$\|\mathbf x_{\mathrm{mouth},xy}\|_2<r_{\mathrm{inner}}$ in the receiving
container frame. This criterion scores pouring configuration; received
particle counts and liquid fractions are not part of the success test.

\begin{center}
\begin{minipage}{\linewidth}
\small
\captionof{table}{Shared success criteria for simulation replay, policy evaluation, and robot-refinement ablation.}
\label{tab:simulation-success-criteria}
\label{tab:ablation-success-criteria}
\setlength{\tabcolsep}{4pt}
\renewcommand{\arraystretch}{1.12}
\begin{tabularx}{\linewidth}{@{}p{0.17\linewidth}X@{}}
\toprule
Task & Success criterion \\
\midrule
Pick and place & The object has previously been lifted by at least
25\,mm while hand contact force exceeded 0.005\,N. Its current projected
footprint overlaps the container cavity, expanded by 10\,mm, by at least
80\%; its centroid has signed distance at least $-10$\,mm from the cavity
boundary (positive inside), and its bottom differs from the cavity floor by less than 15\,mm. \\
Functional grasp & Object-bottom height increases by at least 25\,mm;
both hand contact force and contact force on the asset's designated
functional region exceed 0.005\,N. \\
Tissue extraction & The tissue was previously inside the box and
subsequently contacted the hand with force above 0.005\,N. All tissue
vertices have left the box interior test region. \\
Water pouring & The source container was previously lifted by at least
25\,mm while hand contact force exceeded 0.005\,N. Its mouth is now above
and projects strictly inside the receiving opening, and its local
$+Z$ axis tilts more than $10^\circ$ from world $+Z$. \\
Laptop closure & Hinge-angle magnitude is at most $5^\circ$ and angular
speed is below 0.1\,rad/s for 0.2\,s continuously. \\
Drawer closure & Drawer-displacement magnitude is at most 5\,mm and
slider speed is below 0.08\,m/s for 0.2\,s continuously. \\
\bottomrule
\end{tabularx}
\end{minipage}
\end{center}

\subsection{Controllability}
\label{app:table6-metrics}

We also evaluate whether generated videos follow the requested layout,
interaction and motion. Paired generations hold the targets and
appearance inputs fixed while changing the conditioning format.

\paragraph{Paired generation.}
\label{app:diversity-protocol}
\label{app:prompt-control-baseline}
We compare 384 Sketch videos with 384 Text generations: 24 task variants
with 16 requests each. Pairs share seeds, object images and sampling settings. Text retains
the action description and states the same spatial and motion targets
explicitly, without sketch-video input.

\paragraph{Layout, interaction and motion.}
Coordinates are normalized by image width and height. For initial
object-box centers $\mathbf c,\mathbf c^\star$ and projected major-axis
angles $\theta,\theta^\star$, Layout uses
\begin{equation}
 e_{\mathrm{center}}=\frac{\|\mathbf c-\mathbf c^\star\|_2}{\sqrt{2}},
 \quad
 e_{\mathrm{axis}}=\min_{k\in\mathbb Z}|\theta-\theta^\star+k\pi|.
 \label{eq:metric-control-layout}
\end{equation}
Center error must not exceed 0.08. When reference elongation is at least
1.25, the observed axis must be observable and agree within $30^\circ$.
Interaction requires matching anatomical hand, coarse contact region,
and interaction mode. Regions distinguish handles, body/sidewall, upper
broad face, head/neck, drawer handle, lid width-center, and upper paper edge.

For Motion, observed and reference object-center paths
$P,Q\in\mathbb R^{32\times2}$ are resampled uniformly in arc length and
translated to their respective first points. We compute
\begin{equation}
 e_{\mathrm{path}}=\sqrt{\frac{1}{64}\sum_{k=1}^{32}\|P_k-Q_k\|_2^2},\qquad
 e_{\mathrm{end}}=\frac{\|P_{32}-Q_{32}\|_2}{\sqrt{2}}.
 \label{eq:metric-control-path}
\end{equation}
Both errors are normalized by the unit-frame diagonal and must not exceed
0.08. Observed peak displacement must reach half the reference amplitude,
with direction agreeing within $45^\circ$; no rotation or scale fitting is
applied. Reference displacement must be at least 0.015. Tracks require
at least five observations, 70\% coverage, and valid endpoints. Deforming reference
objects use their exported time-varying vertices.

For metric $m$, request $i$, and task group $g$, let $b^{(m)}_{g,i}=1$
for a confirmed match and zero otherwise. Accuracy is
\begin{equation}
 \mathrm{Acc}_m=\frac{100}{24}\sum_{g=1}^{24}
 \frac{1}{16}\sum_{i=1}^{16}b^{(m)}_{g,i}.
 \label{eq:metric-control-accuracy}
\end{equation}
Equal group sizes make this accuracy over all 384 requests. Avg. equally
weights Layout, Interaction, and Motion.

\paragraph{Observation and review.}
\label{app:control-review}
To obtain the observations used in these tests, SAM3 tracks objects
in 40 RGB frames; Qwen3-VL-4B~\cite{qwen3vl} observes
hand, region, and action mode from 12 frames without requested labels.
Model-assisted review covers 177 flagged clips using six RGB and sketch
frames, with human verification; a label-blind audit covers one clip per
task group. Tracking identity switches in both audited paper-task samples
leave all 64 paper-task geometric tracks unconfirmed. Unconfirmed
Layout/Interaction/Motion counts are 51/0/43 for Text and 61/12/45 for
Sketch; these cases count as nonmatches within the full denominator.

\paragraph{Uncertainty and sensitivity.}
We quantify uncertainty with 10,000 paired task-bootstrap resamples
over 24 task groups. Layout
improves by 61.72 percentage points (95\% interval [51.82, 70.31]), Motion
by 61.20 [45.05, 75.79], and Interaction by 4.17 [$-3.91$, 13.02]. The
Interaction interval includes zero.
Table~\ref{tab:control-threshold-sensitivity} varies the error threshold.
Over 20 within-task target derangements, mean Sketch Layout and Motion
accuracy fall to 1.72\% and 26.13\%. Both checks reuse the main observations
and missing-case policy.

\par\medskip\noindent
\begin{minipage}{\linewidth}
\centering\small
\captionof{table}{Controllability accuracy (\%) under alternative error thresholds.}
\label{tab:control-threshold-sensitivity}
\begin{tabular}{@{}ccccc@{}}\toprule
Threshold & \multicolumn{2}{c}{Layout} & \multicolumn{2}{c}{Motion} \\
\cmidrule(lr){2-3}\cmidrule(l){4-5}
& Text & Sketch & Text & Sketch \\
\midrule
0.04 & 3.39 & 64.32 & 3.91 & 43.75 \\
0.06 & 6.51 & 69.27 & 6.77 & 60.42 \\
0.08 & 11.46 & 73.18 & 9.11 & 70.31 \\
0.10 & 16.67 & 75.00 & 12.50 & 72.66 \\
\bottomrule
\end{tabular}
\end{minipage}
\par\medskip

\Needspace{7\baselineskip}
\subsection{Spatial Correspondence after Temporal Alignment}
\label{app:spatial-correspondence}
Beyond adherence to the requested targets, we examine whether the
generated object appearance remains spatially consistent with the
retained geometry after temporal alignment. For 60 trajectories sampled
uniformly across tasks, we compare DTW-aligned sketch-object projections
with SAM3 masks from the corresponding human video frames. We report
mask intersection over union and object-center deviation normalized by
the image diagonal
$\sqrt{W^2+H^2}$. Frames with an empty mask are excluded; frames with
two nonempty masks and zero overlap remain in the evaluation with
IoU zero. We pool all valid frames across the 60 trajectories rather
than averaging trajectory-level means. The reported mean IoU is 0.7663, and the mean normalized
center deviation is 0.01743.

%% file: append/e_extensions.tex
\Needspace{10\baselineskip}
\section{Extension Experiments}
\label{app:extensions}

\subsection{Cross-Embodiment Data Synthesis and Replay}
\label{app:cross-embodiment}

We extend Sketch data synthesis and motion replay to three arm-hand
configurations: Franka with a Robotiq gripper, UR7e with an Inspire hand,
and UR3e with a Sharpa hand. Each configuration is evaluated on 72
simulation replay cases, with 24 cases each for pick and place,
functional grasp, and other manipulation. Table~\ref{tab:cross-embodiment}
reports replay success rates. Successful replay in all three task groups extends the pipeline beyond
the Adam-U embodiment used in the main experiments. Figure~\ref{fig:cross-embodiment-replay} illustrates the replay motions
across the three configurations.

\par\medskip\noindent
\begin{minipage}{\linewidth}
\centering
\captionof{table}{Cross-embodiment replay success rates (\%).}
\label{tab:cross-embodiment}
\begingroup
\small
\setlength{\tabcolsep}{1pt}
\renewcommand{\arraystretch}{1}
\begin{tabular*}{.86\linewidth}{@{\extracolsep{\fill}}lcccc@{}}
\toprule
Embodiment & \shortstack{Pick \&\\Place} & \shortstack{Functional\\grasp} & Manipulation & Avg. \\
\midrule
UR3e + Sharpa & 12.5 & 25.0 & \textbf{37.5} & 25.0 \\
Franka + Robotiq & \textbf{58.3} & \textbf{83.3} & 16.7 & \textbf{52.8} \\
UR7e + Inspire & 37.5 & 66.7 & 20.8 & 41.7 \\
\bottomrule
\end{tabular*}
\endgroup
\end{minipage}\par\smallskip

\par\smallskip\noindent
\begin{minipage}{\linewidth}
\centering
\includegraphics[width=\linewidth]{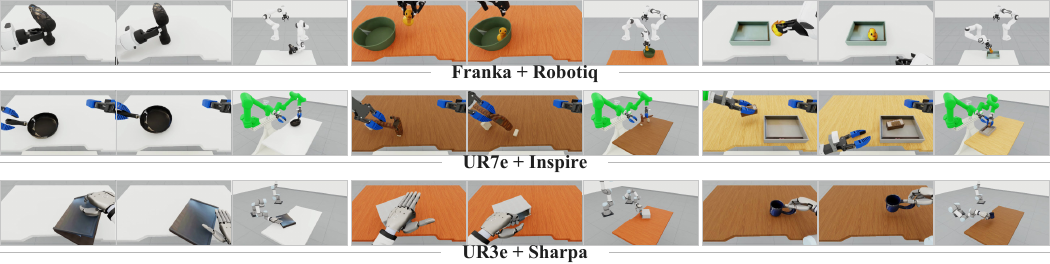}
\captionof{figure}{Cross-embodiment replay. Each row shows three tasks; each task has
two chronological first-person frames followed by a side view.}
\label{fig:cross-embodiment-replay}
\end{minipage}\par\smallskip

\Needspace{9\baselineskip}
\subsection{Real-Robot Rollout Visualizations}
\label{app:real-rollout-visualizations}

Figure~\ref{fig:real-robot-rollouts} shows rollouts on the five main tasks
and two extension tasks. Laptop closure and drawer closure use separately
trained policies and are evaluated separately from the five-task comparison.

\par\smallskip\noindent
\begin{minipage}{\linewidth}
\centering
\includegraphics[width=.89\linewidth]{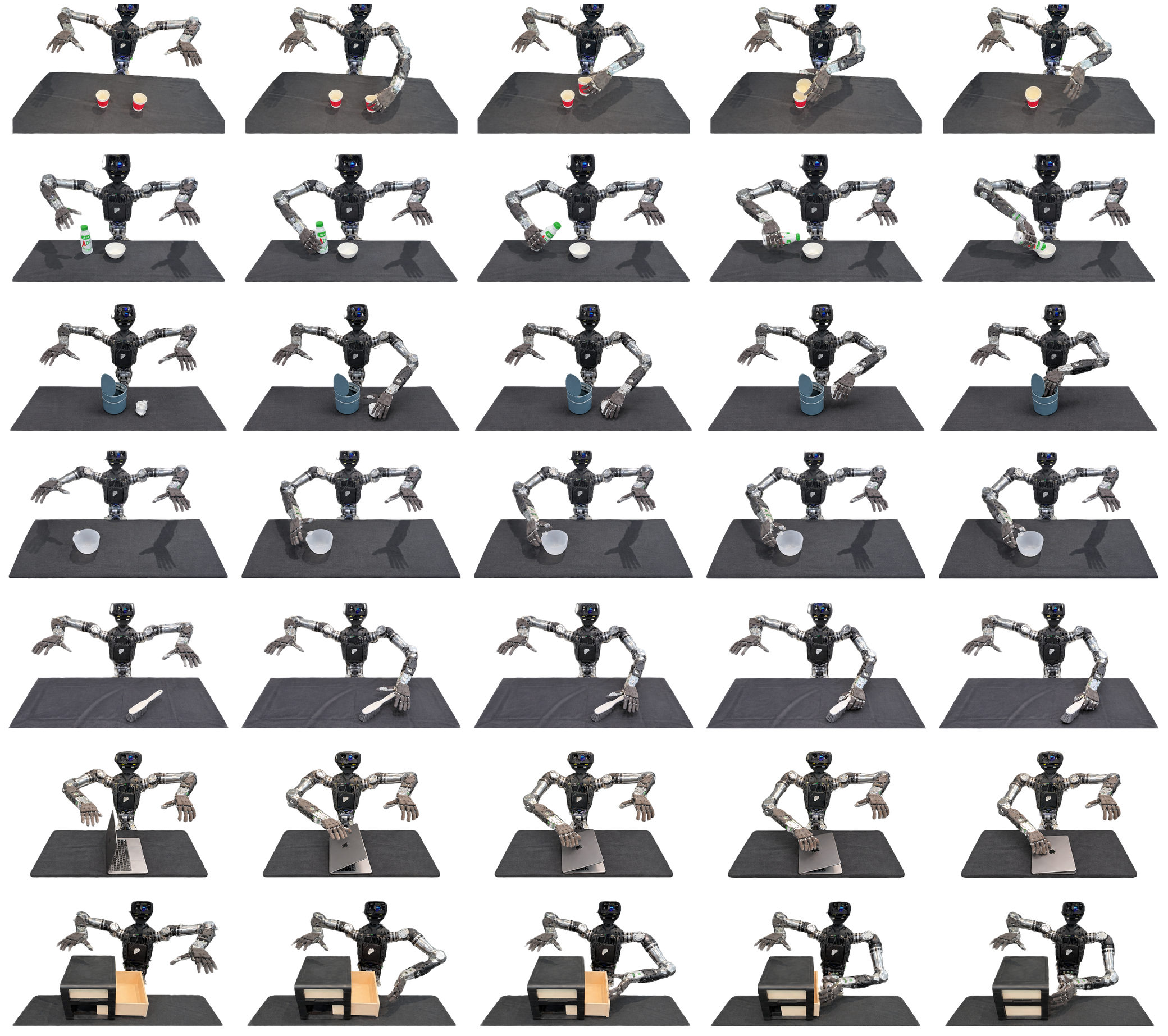}
\captionof{figure}{Real-robot rollouts. Each row shows five successive
frames. From top to bottom: cup stacking, pouring water into a bowl,
trash disposal, measuring-cup handle grasping, brush pickup, laptop closure,
and drawer closure.}
\label{fig:real-robot-rollouts}
\end{minipage}\par\smallskip